\documentclass[conference]{IEEEtran}
\usepackage{times}

\usepackage[numbers]{natbib}
\usepackage{multicol}
\usepackage{xcolor}
\colorlet{latbg}{orange!85!black}\colorlet{latsign}{red!70!black}\colorlet{latevt}{blue!75!black}
\usepackage{graphicx}

\graphicspath{{figures/}}
\usepackage{booktabs}
\usepackage{array}
\usepackage{tikz}
\usetikzlibrary{positioning,arrows.meta,fit,calc,backgrounds}
\usepackage[bookmarks=true]{hyperref}

\newcommand{\sys}{ReSOAR}
\newcommand{\code}[1]{\texttt{\small #1}}

\hypersetup{pdfauthor={Jan Stiefel, Arthur Alleaume, Jonathan Allen, Qi Wu, Brendan Tidd, Jiajun Liu}, pdftitle={ReSOAR: Towards Responsive and Self-organizing Agentic Robot Systems}}

\begin{document}

\title{ReSOAR: Towards \textbf{Re}sponsive and \textbf{S}elf-\textbf{o}rganizing\\\textbf{A}gentic \textbf{R}obot Systems}

\author{Jan Stiefel\textsuperscript{1},
Arthur Alleaume\textsuperscript{1,2},
Jonathan Allen\textsuperscript{1,3},
Qi Wu\textsuperscript{4,6},
Brendan Tidd\textsuperscript{1},
Jiajun Liu\textsuperscript{1,5,6}\\[4pt]
\normalsize\textsuperscript{1}CSIRO Technology, Australia\qquad
\textsuperscript{2}\'Ecole Centrale de Nantes, France\\
\normalsize\textsuperscript{3}CentraleSup\'elec, France\qquad
\textsuperscript{4}The University of Adelaide, Australia\\
\normalsize\textsuperscript{5}The University of Queensland, Australia\qquad
\textsuperscript{6}Responsible AI Research Centre, Australia}

\maketitle

\begin{abstract}
Agentic robot systems, in which multimodal large language models (MLLMs) plan and act through tools, can follow open-ended instructions. When controlling a physical robot that works alongside people, however, they are slow to react and hard to extend: a capable model needs seconds per decision, so a robot told to stop keeps walking until the model finishes its turn, and every new behavior still requires new code or training data. We present \sys{}, a transferable framework that makes agentic robots responsive and adaptive. It reaches the robot only through a tool interface, so it is not tied to particular hardware, and it keeps the LLM out of the control loop wherever possible. A planner self-organizes each task once, at run time, as a \emph{semi-formal task graph}: steps in natural language, joined by formal rules for when each starts and stops, with priorities and signals. While it runs, background reflexes driven by a fast decision model and an operating-system-style interrupt hierarchy halt, resume, preempt or redirect the robot directly in code, and the planner is consulted only when something needs its judgment. The same components make the robot adaptive: from a single sentence, optionally with one demonstration, the system composes a new reflex or task graph and has it running within seconds, without collecting data or training any model. We implement \sys{} with Razmo, an articulated sensor head with color, depth, thermal and audio sensing and onboard compute that lets the robot look around without turning its body and can be mounted on different robots. With Razmo on a Unitree G1 humanoid, \sys{} carries out open-ended tasks that need a newly acquired reflex, a search conditioned on object relationships, or an active search for a hidden object within a confined area.
\end{abstract}

\IEEEpeerreviewmaketitle

\section{Introduction}

Recent work has explored the use of multimodal large language models (MLLMs) as agents for robot control. Rather than executing a fixed policy, a model reads the robot's sensors, reasons about an open-ended instruction and calls tools that move the robot~\cite{pmlr-v205-ichter23a,huang2022inner,liang2023code,yao2023react}. Bringing such agents onto a physical robot that works alongside people, however, raises three problems. The first is \emph{latency}: a capable model needs seconds per decision, so when it sits in the control loop, a robot told to stop keeps walking until the model's turn ends. The second is \emph{coupled perception}: a camera fixed to the body only sees where the body faces, so a humanoid cannot watch a person and check the floor ahead at the same time. The third is \emph{extensibility}: adding a behavior still means writing code or collecting training data, whereas users would rather say what they want: ``stop when I cross my arms'', ``find my keys'', or teach the robot to do things with a single demonstration.

We argue that each decision and action should be made by the part of the system whose latency and capability suit it. Decisions that require more complex reasoning still go to a capable LLM, but decisions that must be made promptly should be taken by coded logic or a fast decision model that directly controls the robot, as wired by the LLM.

Following this idea, we present \sys{}, a framework for responsive and self-organizing agentic robots. \sys{} treats the planner LLM as a orchestrator rather than a controller. The planner organizes each task as a \emph{semi-formal task graph}, using natural-language-style steps joined by formal outcome rules; a builder model compiles the steps into sandboxed programs, and the planner revises the graph only when events call for it. Below the planner, reflexes built on deterministic programs or a fast decision model, with an operating-systems-like interrupt hierarchy act on the robot directly in code, on top of a fixed safety layer. Together these components let the robot \emph{acquire a behavior from an instruction}: a single sentence, optionally with one demonstration, becomes a reflex for a new sign or a task graph for a new task, and runs within seconds. None of the models are trained for this, although specialist models can still be added as reflexes or skills. \sys{} is transferable across hardware: it reaches the robot only through a tool interface, and a short note on each sensor's capabilities adapts it to the sensors available. To implement it, we built \emph{Razmo}, an articulated sensor head that decouples where the robot looks from where it moves and clamps onto different robots; Razmo on a Unitree G1 humanoid is one of many possible hardware options.

\begin{figure}[t]
  \centering
  \input{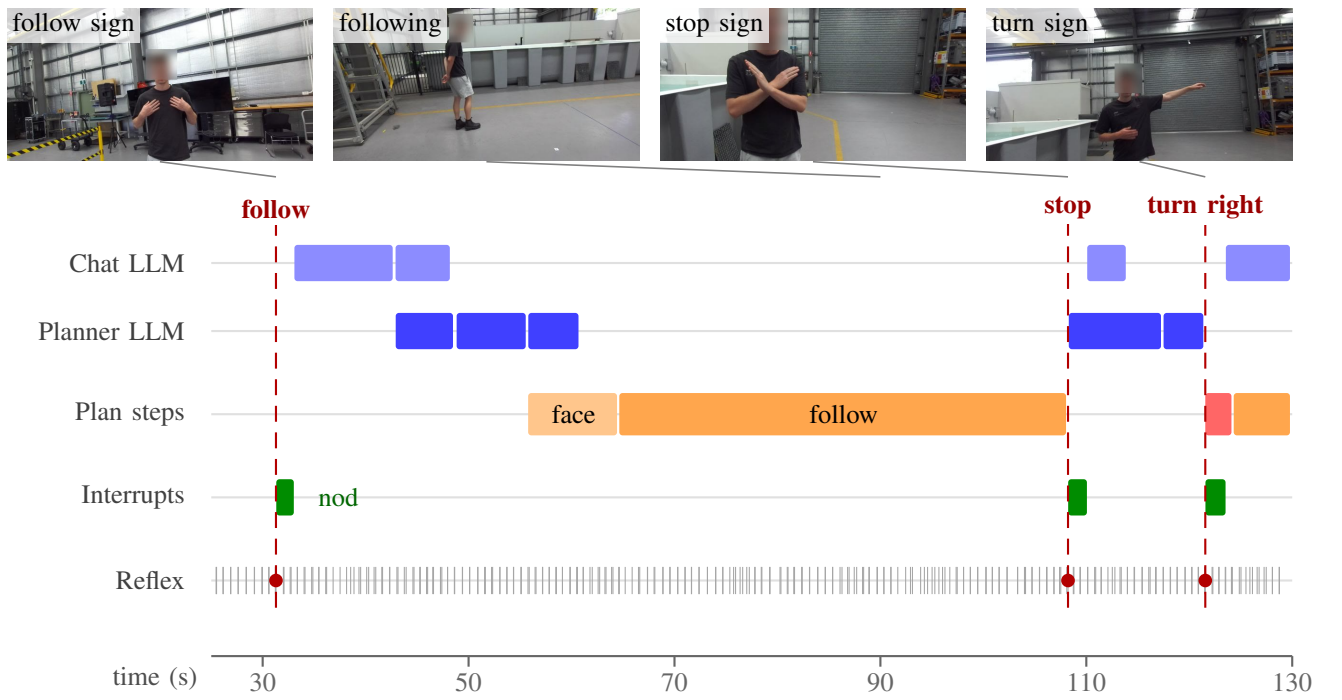}
  \caption{The robot's view and the execution of the follow run, from the recorded session. The reflex gets a fresh answer from the fast decision model about every 0.6\,s (gray ticks, which come in pairs for consistency). Once it reports a sign (red), the sign acts in code at once: the robot nods, and a stop or turn sign ends the follower or preempts it with a turn. The chat brain and the planner (blue) take seconds per call and set up the follow plan only after the first sign.}
  \label{fig:teaser}
\end{figure}

Fig.~\ref{fig:teaser} shows a running example from a recorded ReSOAR session. A reflex monitors the person's gestures for three signs: both hands on the chest (follow), crossed forearms (stop) and one arm stretched out (turn right). When the person puts both hands on the chest, the robot nods at once, and the brains then set up a follow plan wired to the signs. From then on, once the reflex reports a stop or turn sign, the first motion command reaches the robot about 0.15\,s later, while the LLMs, which take several seconds per call, are notified about it afterwards. ReSOAR acquired the ability to recognize and respond to signals without any training.

In summary, our contributions are:
\begin{enumerate}
  \item self-organizing, semi-formal task graphs, in which natural-language steps are compiled into sandboxed programs, run concurrently with priorities and signals, and are revised by the planner as events occur;
  \item a responsive execution hierarchy of safety rules, code-level interrupts and reflexes on a fast decision model, which keeps LLM involvement to a minimum and, with the task graphs, lets the robot acquire new behaviors from instructions without training;
  \item a transferable design in which the framework reaches the robot only through tools and capability notes that allow connection to available sensors, implemented with Razmo, an articulated sensor head that decouples gaze from locomotion and mounts on different robots; and
  \item a demonstration with Razmo on a Unitree G1 humanoid across five task families, each specified through instructions only.
\end{enumerate}

\section{Related Work}

\textbf{Language models for robot control.}
LLMs ground plans in learned skills~\cite{pmlr-v205-ichter23a}, close the loop with language feedback~\cite{huang2022inner}, write programs over robot APIs~\cite{liang2023code,singh2023progprompt,huang2023voxposer} and interleave reasoning with tool calls~\cite{yao2023react}. In vision-language navigation~\cite{anderson2018vln}, pretrained models navigate without fine-tuning~\cite{shah2022lmnav,zhou2024navgpt,yokoyama2024vlfm}, and frontier models now steer every action~\cite{zhou2026embodied}, though with gaps in body awareness, and carry experience across sessions~\cite{zhao2026navharness}. These systems produce one sequential program or query the model at every step; in \sys{} the program is a concurrent graph that runs beside persistent reflexes and is revised on events.

\textbf{VLA models and fast/slow hierarchies.}
Vision-language-action models~\cite{brohan2023rt2,kim2024openvla,BlackK-RSS-25,driess2023palme} and dual-process hierarchies~\cite{kahneman2011thinking,shi2025hirobot,bjorck2025gr00t} fix the split between slow and fast parts at training time; in \sys{} the planner assembles the fast tier anew for each task, without training.

\textbf{Layered architectures and active perception.}
Like subsumption~\cite{brooks1986robust}, three-layer architectures~\cite{gat1998three} and behavior trees~\cite{colledanchise2018behavior}, \sys{} places reactive behavior beneath deliberation, but an LLM writes its sequencing layer and reflexes extend its reactive layer in words. We carry operating-system abstractions for LLM agents~\cite{packer2023memgpt,mei2024aios} over to the robot's head and base, keep programs that worked as skills~\cite{wang2023voyager}, and, following active perception~\cite{bajcsy1988active,aloimonos1988active}, schedule gaze as a resource of its own.

\section{System Architecture}

\begin{figure}[t]
  \centering
  \begin{tikzpicture}[
      font=\scriptsize,
      box/.style={draw=black!55, rounded corners=3pt, minimum width=5.6cm, minimum height=0.8cm, align=center, inner sep=2pt},
      sub/.style={draw=black!45, rounded corners=2pt, minimum width=1.68cm, minimum height=0.74cm, align=center, inner sep=1pt, fill=white, font=\tiny},
      lab/.style={font=\tiny, text=black!70, inner sep=2pt},
      arr/.style={-{Stealth[length=1.6mm]}, semithick, draw=black!70}]
    \node[box, fill=blue!10] (brains) at (0,0) {\textbf{Brains}: chat and planner\\[-1pt]{\color{black!60}capable LLM $\cdot$ 7--8\,s per call, woken by events}};
    \node[box, fill=blue!4] (builder) at (0,-1.45) {\textbf{Builder}: a step in words $\rightarrow$ sandboxed Python\\[-1pt]{\color{black!60}code LLM $\cdot$ about 11\,s, once per step}};
    \node[sub] (intr)  at (-1.82,-3.2) {\textbf{Interrupts}\\halt $\cdot$ resume $\cdot$ stop\\in code, $<$3\,ms};
    \node[sub] (graph) at (0,-3.2)     {\textbf{Task graphs}\\steps $\cdot$ priorities\\start in 1--4\,ms};
    \node[sub] (refl)  at (1.82,-3.2)  {\textbf{Reflexes}\\checked look 0.86\,s\\a new one every 0.43\,s};
    \node[above=0.05cm of graph, inner sep=1pt] (rtitle) {\textbf{Runner}: code + fast model {\color{black!60}$\cdot$ model call 0.58\,s}};
    \begin{scope}[on background layer]
      \node[draw=black!55, rounded corners=3pt, fill=orange!12, fit=(intr)(refl)(rtitle), inner sep=3pt, minimum width=5.6cm] (runner) {};
    \end{scope}
    \node[box, fill=green!10] (safety) at (0,-4.65) {\textbf{Safety}: fixed rules, no model\\[-1pt]{\color{black!60}under every base command $\cdot$ 10\,Hz}};
    \node[box, fill=black!6] (body) at (0,-6.0) {\textbf{Body} via MCP: head and base\\[-1pt]{\color{black!60}color, depth, thermal, microphones, IMU}\\[-1pt]{\color{black!60}picture 0.1\,s $\cdot$ command 0.06\,s}};
    \draw[arr] ($(brains.south)+(-1.2,0)$) -- node[lab, right] {plans, plan changes} ($(builder.north)+(-1.2,0)$);
    \draw[arr] ($(builder.south)+(-1.2,0)$) -- node[lab, right] {step programs} ($(runner.north)+(-1.2,0)$);
    \draw[arr] (runner.south) -- node[lab, right] {motions: signal $\to$ robot 0.15\,s} (safety.north);
    \draw[arr] (safety.south) -- node[lab, right] {base and head commands} (body.north);
    \draw[arr] (runner.east) -- ++(0.3,0) |- node[lab, pos=0.25, rotate=90, below] {outcomes, reports, errors} (brains.east);
    \node[font=\scriptsize\bfseries, text=black!75] (person) at (-3.35,0.9) {Person};
    \draw[arr] (person.east) -| node[lab, pos=0.25, above] {messages} ($(brains.north)+(-1.8,0)$);
    \draw[arr] (person.south) |- node[lab, pos=0.3, rotate=90, above] {``stop'', ``wait'', ``go on''} (intr.west);
  \end{tikzpicture}
  \caption{The layers of \sys{}. The brains and the builder (blue) write programs but never steer the robot. The runner (orange) executes task graphs, reflexes and interrupts with code and the fast decision model, and safety (green) guards every base command. Urgent words and reflex signals reach the interrupts directly; only outcomes, confirmed reports and errors go back up to the brains. Times are measured means from the recorded sessions (Table~\ref{tab:latency})}
  \label{fig:architecture}
\end{figure}
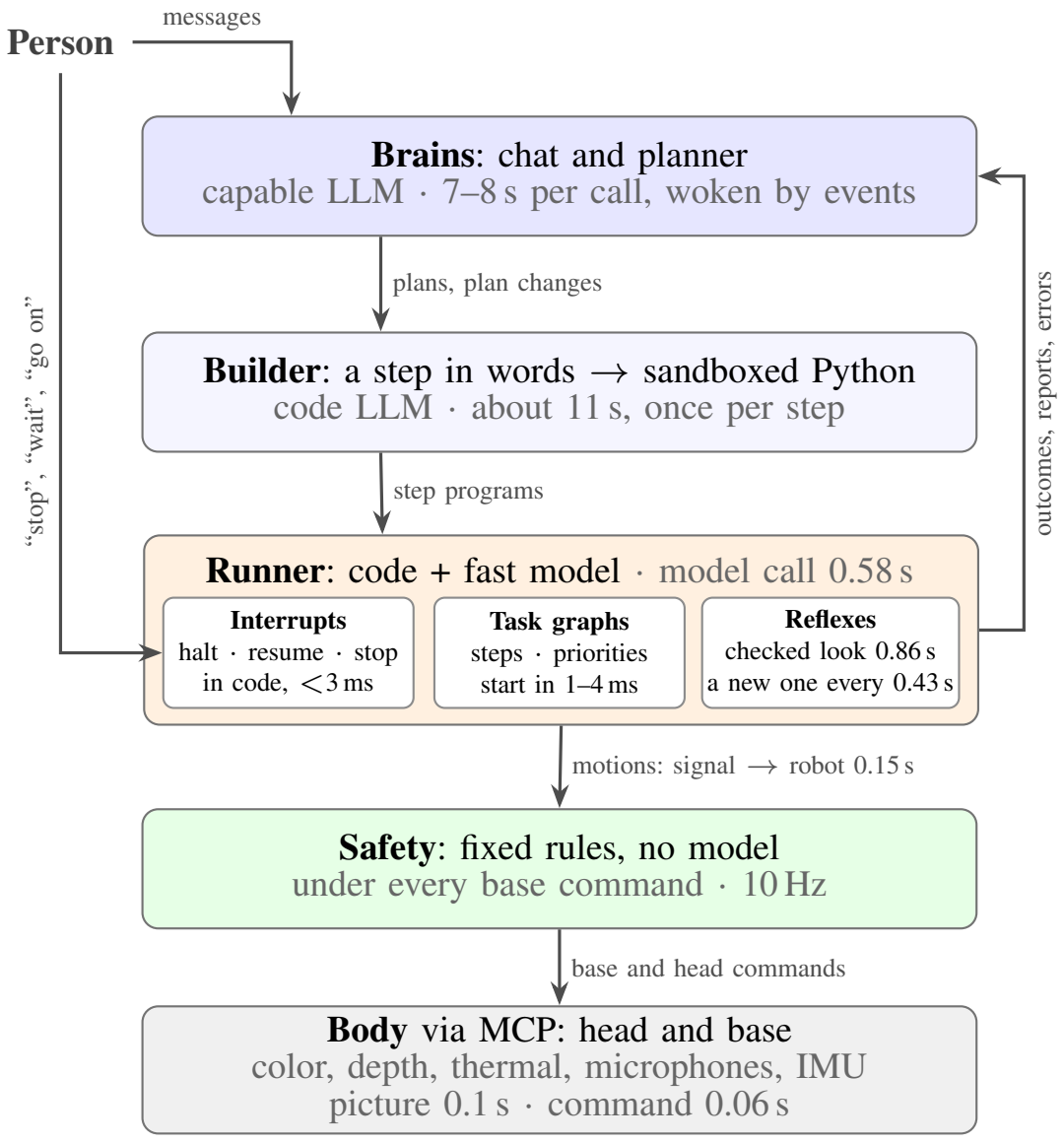

\sys{} is a robot-agnostic, ROS-based framework that reaches the hardware through a flexible interface, e.g. a Model Context Protocol (MCP)~\cite{mcp2024} server that exposes the robot's sensors and motion as tools, so any robot that provides such a server can host it. Our implementation uses Razmo, an articulated sensor head (Sec.~\ref{sec:head}), and the framework runs on Razmo's computer or on a separate machine. Fig.~\ref{fig:architecture} shows the layers of the framework, and Table~\ref{tab:levels} summarizes where each kind of decision is made.

\begin{table}[t]
  \centering
  \caption{Where decisions are made, from slowest to fastest.}
  \label{tab:levels}
  \footnotesize
  \begin{tabular}{@{}>{\raggedright}p{1.45cm}>{\raggedright}p{1.85cm}>{\raggedright\arraybackslash}p{4.05cm}@{}}
    \toprule
    Level & Decided by & Examples \tabularnewline
    \midrule
    Brains & capable LLM & decompose a task, recover from failure, talk to people \tabularnewline
    Builder & code LLM & how one step is carried out \tabularnewline
    Steps & code, fast model & which move next, is the door open, is the target reached \tabularnewline
    Reflexes & fast model, code & a hand signal, a stuck body, a person entering \tabularnewline
    Interrupts & code & halt, resume, stop, start a skill \tabularnewline
    Safety & code & slow, stop, steer away, back off \tabularnewline
    \bottomrule
  \end{tabular}
\end{table}

\subsection{Hardware: the Razmo head}
\label{sec:head}

\begin{figure}[t]
  \centering
  \setlength{\tabcolsep}{1pt}
  \begin{tabular}{ccc}
    \includegraphics[height=4.3cm]{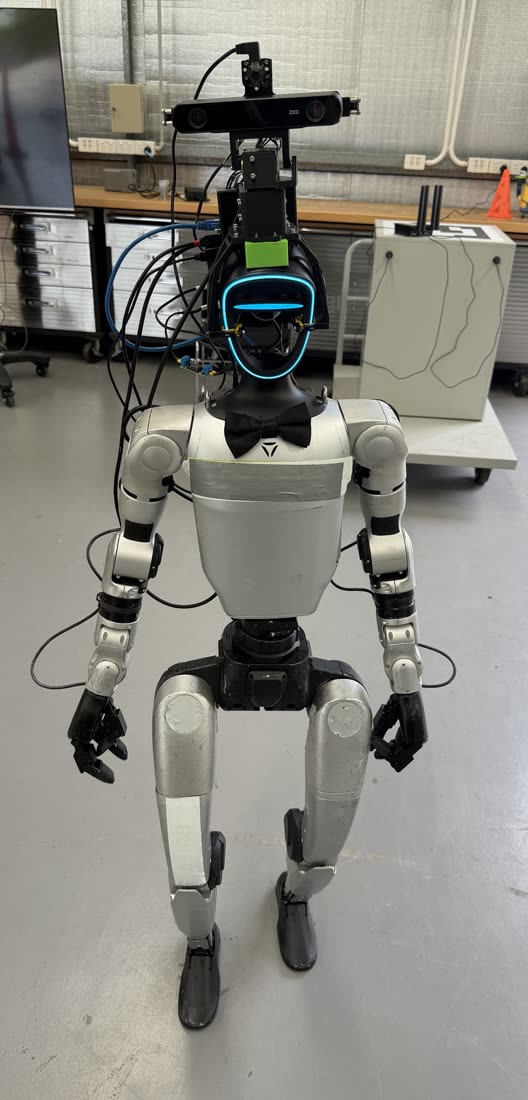} &
    \includegraphics[height=4.3cm]{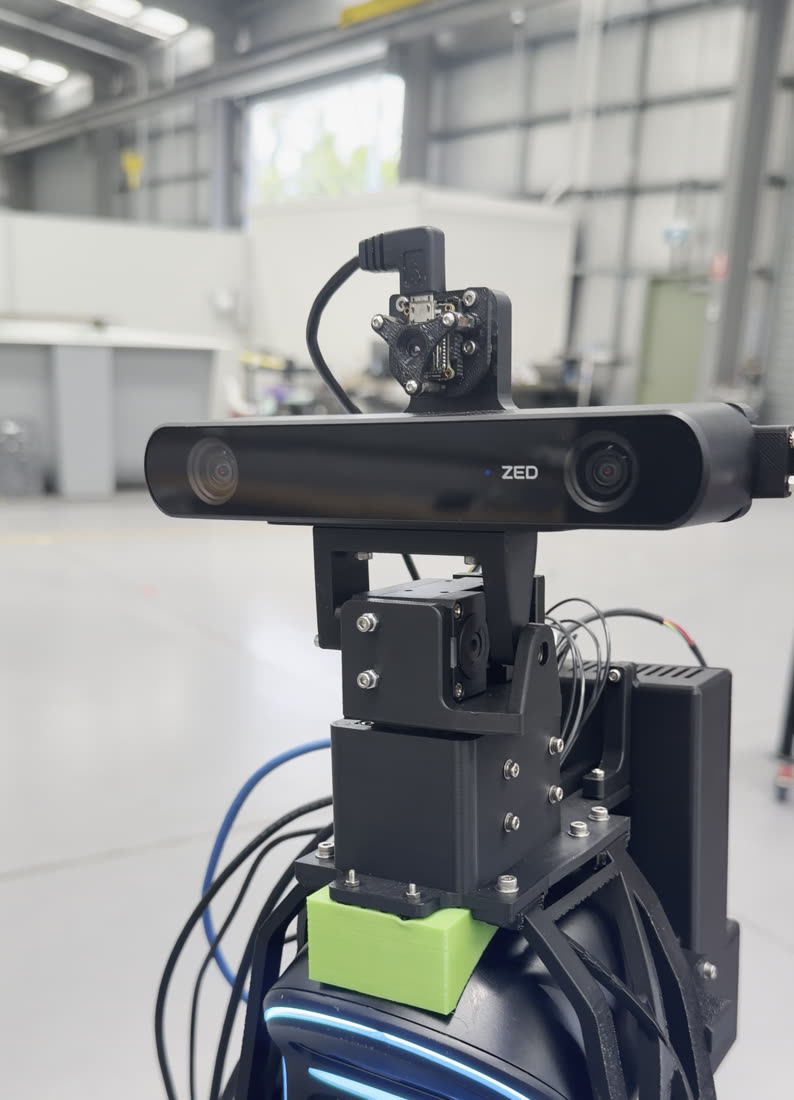} &
    \includegraphics[height=4.3cm]{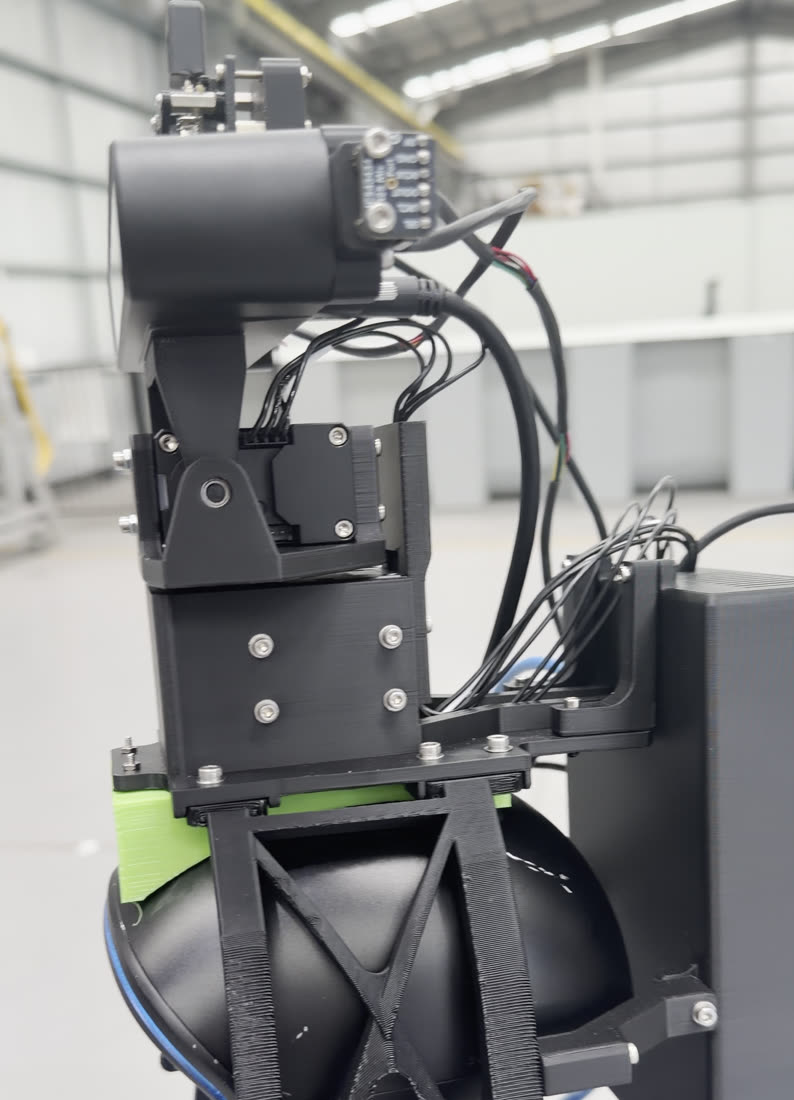} \\
    \footnotesize (a) & \footnotesize (b) & \footnotesize (c)
  \end{tabular}
  \caption{Razmo on a Unitree G1. (a)~Mounted on the robot. (b)~The ZED~2i and thermal camera on the pan (XM540) and tilt (XM430) servos. (c)~The 3D-printed legs with TPU grips, and the Jetson enclosure.}
  \label{fig:head}
\end{figure}

We designed Razmo, our articulated sensor head, so that the robot can look independently of how its body moves, and the head mounts on different robots without modification (Fig.~\ref{fig:head}). Two Dynamixel servos form the pan--tilt neck. The structure is 3D printed in PLA, and TPU grips clamp it onto the host, so only the legs and grips differ between the Unitree G1 and OpenArm~\cite{openarm} versions. The pan range spans $\pm90^\circ$ and the tilt range $-83^\circ$ to $+13^\circ$, enough to look at the floor right at the robot's feet. A ZED~2i stereo camera provides a $100^\circ$ color image, aligned depth and an IMU; a Lepton thermal camera and two microphones add additional sensing modalities for perception and communication (Table~\ref{tab:head}). With a Jetson in an enclosure on the platform, the head is self-contained and needs only power and a network connection.

\begin{table}[t]
  \centering
  \caption{Perception capabilities Razmo gives the agent.}
  \label{tab:head}
  \footnotesize
  \begin{tabular}{@{}>{\raggedright}p{1.35cm}>{\raggedright}p{3.0cm}>{\raggedright\arraybackslash}p{3.0cm}@{}}
    \toprule
    Capability & How & What it enables \tabularnewline
    \midrule
    Quick search & a panorama with depth in one call; a brief left--ahead--right head scan & finding targets and free space without turning the body \tabularnewline
    Digital zoom & a full-resolution crop of any earlier picture, turning the head first if the region is out of view & reading labels, seeing what a person holds, small or distant objects \tabularnewline
    Depth & stereo depth aligned with color; distances per image region and per detected object & safety, distances to targets, the free way ahead \tabularnewline
    Floor check & tilting to $-45^\circ$ and down to $-83^\circ$ & low obstacles and steps down that depth cannot separate from the floor \tabularnewline
    Thermal & a thermal image; the temperature of a region & real people versus pictures of them, people in the dark, warm objects \tabularnewline
    Sound & two microphones: loudness and side & turning toward a speaker or a noise \tabularnewline
    IMU & orientation and acceleration of the head & noticing that the robot was bumped \tabularnewline
    \bottomrule
  \end{tabular}
\end{table}

ROS~2 nodes drive the neck and sensors, and every command carries a short time-to-live, so the robot stops by itself if the agent stops sending. Each sensor comes with a short capability note (e.g., ``depth does not see low objects on the floor''), and the framework builds its prompts from the notes of whichever tools are present. The same software therefore runs on Razmo alone, on a humanoid, with a sensor missing, or on other hardware that exposes its sensors and motion as MCP tools. Because gaze is decoupled from locomotion, it can be scheduled separately: a step can tilt the head down to check the floor while the body walks, and a reflex can watch a person's hands while other steps look around.

\subsection{The agentic framework}
\label{sec:framework}

The framework has a deliberative part and a responsive part. In the deliberative part, two LLM agents, which we call \emph{brains}, turn each task into a \emph{plan}: a semi-formal task graph of \emph{steps}, each written in natural language or naming a tested \emph{skill}, which a builder compiles and a \emph{runner} executes concurrently (Secs.~\ref{sec:brains}--\ref{sec:builder}). The responsive part handles every decision that cannot wait for an LLM, and we describe it first.

\subsubsection{The fast decision model}
\label{sec:fast}
\sys{} defines only the interface of the fast decision model. A call provides the robot's state, as text and optionally images, together with typed questions, and each answer is a probability (yes or no, one of a few named options, or a bounding box) that is accepted only above a threshold. Any model that answers within a fraction of a second and supports many parallel calls can fill this role; we use Jev\footnote{\code{typesafe/jev-1.14}, accessed through OpenRouter.}. The model is the backbone of the reflexes, but steps use it too: as \emph{guards} that decide from the robot's state whether to stop, as \emph{gates} whose verdict becomes their outcome, and in \emph{decision loops} that choose the next move about once per second. Decision loops handle goals that are easy to describe but hard to measure, such as ``walk out of this bay through the open walkway''.

\subsubsection{Reflexes}
\label{sec:reflexes}
Reflexes are background watchers built on the fast decision model or simple coded rules, and they run independently of any task until they are removed. The brain can add one in plain language (e.g., ``signal \code{stop} when both forearms cross''), and the builder turns it into a loop that may observe but never move the robot. Each look is one atomic query: a short burst of checks on consecutive frames, about 0.1\,s apart, answered only where they agree, so a sign must hold over the burst rather than appear in a single frame. To react as quickly as the model allows, the reflex keeps two looks in flight, staggered by half a look on a shared schedule and in call slots reserved for reflexes, so a fresh, checked answer arrives about every half look. A signal reaches all running plans, the interrupt vectors and the brains, but the planner is woken only if no plan reacts. Reflexes also survive restarts.

\subsubsection{Concurrency, priorities and interrupts}
\label{sec:interrupts}
A step acquires the head or the base with its first call. If a step with higher priority asks for the same resource, it takes over at once: the lower step's motion returns \code{interrupted}, and that step continues once the resource is free. On top of these priorities sits an interrupt hierarchy that ranks safety, reflex signals, a person's words, the brains and the steps. An event such as \code{hand\_signals!stop} is mapped, by the reflex itself or by configurable \emph{interrupt vectors}, to an action that runs in code: \code{halt} takes the head and base from all steps without ending them, \code{resume} gives them back, \code{stop} ends every plan, and other actions start a skill or wake the chat brain. A person's messages pass through this hierarchy first: short commands such as ``stop'' or ``go on'' act by keyword, and the fast decision model checks other messages in parallel with the chat brain.

\subsubsection{Safety}
\label{sec:safety}
At the bottom, a fixed safety layer runs at 10\,Hz between every base command and the base. It stops the robot on stale data, reduces the locomotion speed and requests a head scan when the way ahead is unseen, slows down and stops by distance, steers away from obstacles to the side, and backs off once if something comes very close. A drive that it holds back returns \code{held: <reason>} to the step that issued it, and only a human can arm the base.

\subsubsection{Brains: chat and planner}
\label{sec:brains}
Two LLM agents handle deliberation; in our trials both use Gemini~4 Argon. The \emph{chat} brain talks to people and looks at the scene when a question requires it, but never drives the base. Any request with several stages, conditions or watchers goes to the \emph{planner} as a task. The planner plans the whole task at once and then waits until an event needs a decision: an outcome no step is waiting for, a confirmed report, a failure, or the end of the plan. The number of LLM calls therefore grows with the number of relevant events, not with the length of the task.

\subsubsection{Semi-formal task graphs}
\label{sec:graphs}
A plan is semi-formal: what each step does is written in natural language, while how the steps connect follows a small formal language that the runner checks before the plan starts. Each step has a description or a skill name, a set of possible outcomes, and wiring to other steps. The \code{when} field lists the outcomes that start the step (e.g., \code{find.found} or \code{a.x | b.y}); since a step can start again when they recur, cycles turn the plan into a state machine. \code{until} stops a loop, \code{priority} (0--9) sets access to the head and base, and \code{signals} let a running step trigger handlers without ending. Steps run side by side, much like processes on a multi-core CPU. The wiring amounts to event--condition--action rules over a state machine; unlike behavior trees~\cite{colledanchise2018behavior}, the actions are written in words and compiled only when needed.

ReSOAR organizes task graphs in three ways. First, the planner can leave an outcome unhandled on purpose; when it occurs, the planner adds or replaces steps while the rest of the plan keeps running. Second, a step that worked can be saved as a skill and reused~\cite{wang2023voyager}. Third, the same mechanism adapts the system to its body. On the G1, a calibration graph generated by the planner found that the robot shuffles in place below about 0.2\,m/s and coasts about 0.22\,m after stopping, and turns on 10--15$^\circ$ after a stop at 0.8\,rad/s. The motion primitives now use these values for their minimum speeds and early stops, so that commands such as \code{drive(1.0)} end up where they should. Fig.~\ref{fig:graph} shows a plan that combines a skill, a reflex and a preempting handler.

\begin{figure}[t]
  \centering
  \begin{tikzpicture}[
      font=\scriptsize,
      node step/.style={draw, rounded corners=2pt, align=center, minimum height=0.8cm, text width=2.0cm},
      arr/.style={-{Stealth[length=2mm]}, thick}]
    \node[node step, dashed, fill=orange!10] (reflex) at (0,0) {\textbf{hand\_signals}\\reflex, always on};
    \node[node step, fill=blue!6] (follow) at (-2.0,-1.7) {\textbf{follow}\\skill, loop, prio.~0};
    \node[node step, fill=blue!6] (right) at (2.0,-1.7) {\textbf{right}\\turn $-45^\circ$, prio.~1};
    \draw[arr, red!70!black] (reflex) -- node[left, pos=0.4] {\code{!stop}: until} (follow);
    \draw[arr] (reflex) -- node[right, pos=0.4] {\code{!turn\_right}: when} (right);
    \draw[arr, dashed] (right) -- node[below] {preempts base} (follow);
  \end{tikzpicture}

  \vspace{1mm}
  {\scriptsize
\begin{verbatim}
{"id": "follow", "skill": "follow",
 "with": {"who": "person in the black hoodie"},
 "until": ["hand_signals!stop"]},
{"id": "right", "skill": "turn", "with": {"deg": -45},
 "priority": 1, "max_runs": 10,
 "when": ["hand_signals!turn_right"]}
\end{verbatim}
  }
  \vspace{-2mm}
  \caption{A plan for ``follow me; stop when I cross my arms, turn right when I hold my arm out''. The reflex's \code{turn\_right} signal starts a turn that takes the base from the follower, which then resumes; \code{stop} ends the plan.}
  \label{fig:graph}
\end{figure}

\subsubsection{The builder}
\label{sec:builder}
The builder is an LLM, which can be smaller than the brains' (in our trials it is the same), that compiles each step into a Python function over the robot API, which covers the head, motion, depth, the fast decision model and signals. A sandbox checks the code before it runs and limits how much work a step can do between two awaits, so that no step blocks the others. Problems are sent back to the builder, and compiled steps are cached for reuse.

\begin{figure}[t]
  \centering
  \newlength{\fw}\setlength{\fw}{0.169\columnwidth}
  \newlength{\trajw}\setlength{\trajw}{\dimexpr\fw+1pt\relax}
  \newcommand{\fr}[1]{\includegraphics[width=\fw]{#1}}
  \newcommand{\trial}[4]{%
    \noindent\begin{minipage}[c]{0.5cm}\rotatebox{90}{\parbox{\dimexpr\fw+1pt\relax}{\centering\fontsize{6}{6.6}\selectfont #1}}\end{minipage}%
    \begin{minipage}[c]{\dimexpr\columnwidth-0.5cm\relax}\raggedleft\setlength{\tabcolsep}{0.5pt}\renewcommand{\arraystretch}{0}%
      $\vcenter{\hbox{\begin{tabular}{@{}cccc@{}}\fr{#2_1} & \fr{#2_2} & \fr{#2_3} & \fr{#2_4} \\[1pt]
        \fr{#3_1} & \fr{#3_2} & \fr{#3_3} & \fr{#3_4}\end{tabular}}}$\hspace{2pt}%
      $\vcenter{\hbox{\input{figures/traj_#4}}}$\end{minipage}\par}
  \newcommand{\sep}{\par\nointerlineskip\vspace{1.5pt}\noindent\tikz\draw[dotted, line width=0.6pt, black!55] (0,0) -- (\columnwidth-1pt,0);\par\nointerlineskip\vspace{1.5pt}}
    \noindent\begin{minipage}[c]{0.5cm}\rotatebox{90}{\parbox{\dimexpr\fw+1pt\relax}{\centering\fontsize{6}{6.6}\selectfont Follow and stop}}\end{minipage}%
    \begin{minipage}[c]{\dimexpr\columnwidth-0.5cm\relax}\raggedleft\setlength{\tabcolsep}{0.5pt}\renewcommand{\arraystretch}{0}%
      $\vcenter{\hbox{\begin{tabular}{@{}cccc@{}}\fr{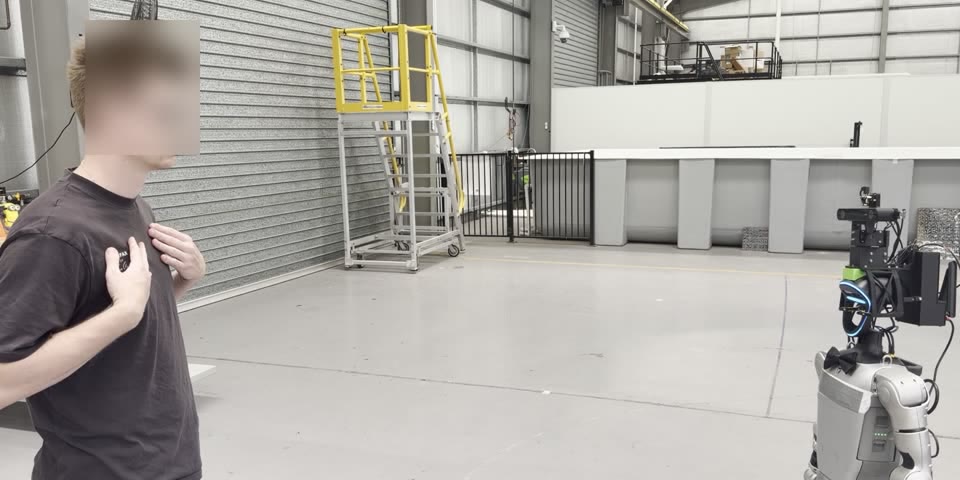} & \fr{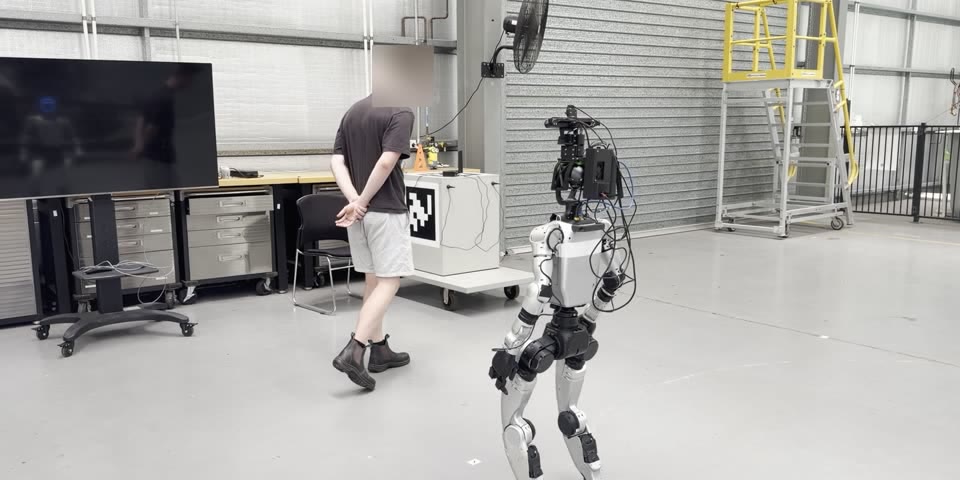} & \fr{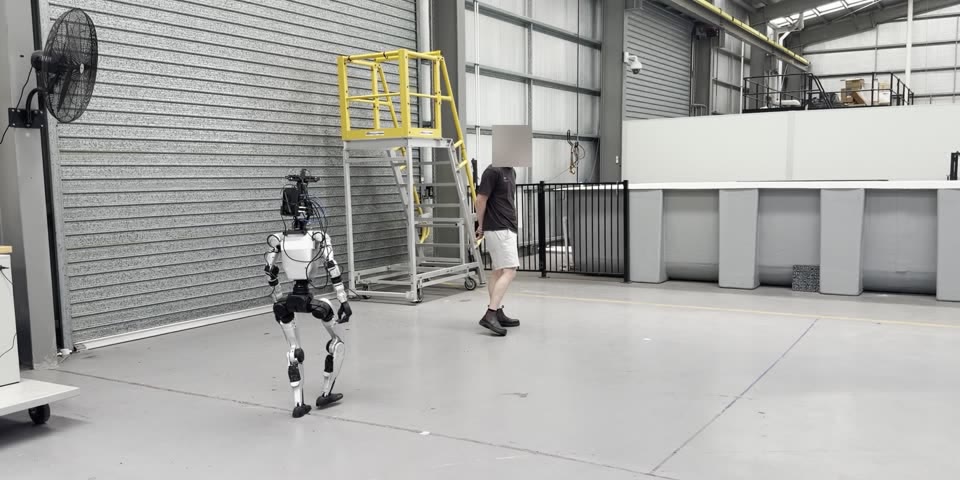} & \fr{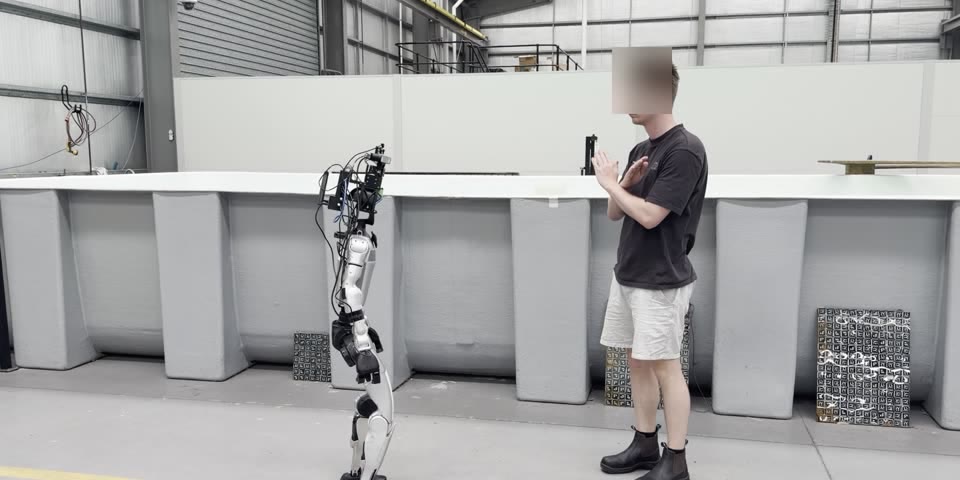} \\[1pt]
        \fr{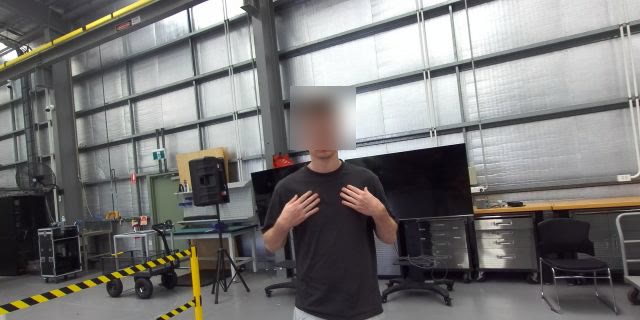} & \fr{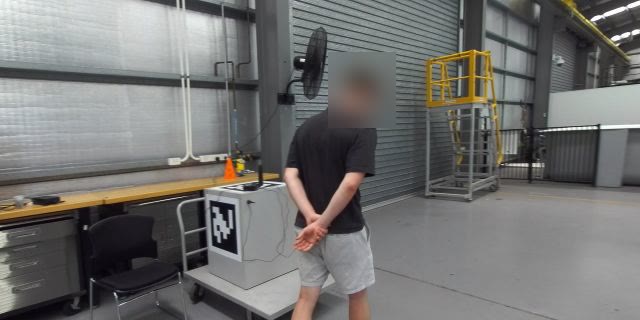} & \fr{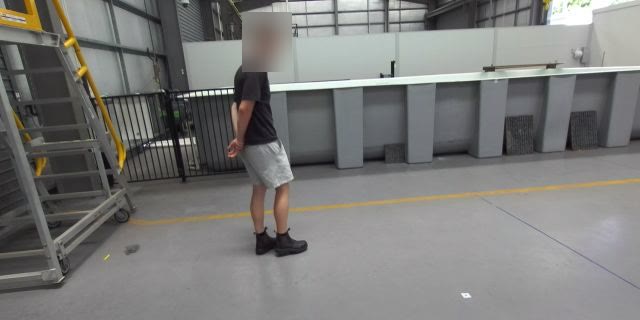} & \fr{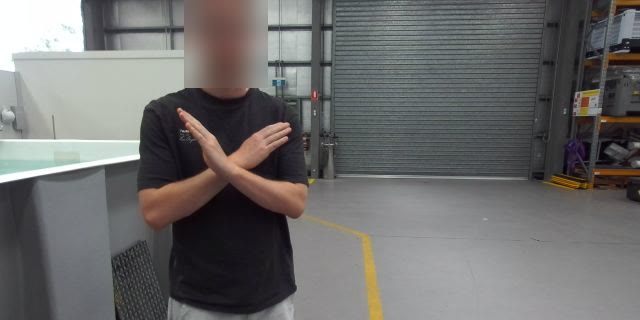}\end{tabular}}}$\hspace{2pt}%
      $\vcenter{\hbox{\begin{tikzpicture}[x=\trajw,y=\trajw]
\draw[black!25, line width=0.3pt] (0,0) rectangle (1,1);
\draw[blue!70!black, line width=0.6pt, line join=round] (0.101,0.622) -- (0.101,0.622) -- (0.101,0.622) -- (0.101,0.623) -- (0.100,0.626) -- (0.100,0.626) -- (0.103,0.641) -- (0.103,0.644) -- (0.104,0.657) -- (0.105,0.661) -- (0.107,0.671) -- (0.108,0.678) -- (0.108,0.678) -- (0.108,0.678) -- (0.109,0.679) -- (0.108,0.679) -- (0.108,0.681) -- (0.108,0.689) -- (0.108,0.694) -- (0.108,0.700) -- (0.107,0.704) -- (0.109,0.707) -- (0.111,0.708) -- (0.111,0.710) -- (0.112,0.712) -- (0.113,0.721) -- (0.118,0.729) -- (0.124,0.735) -- (0.125,0.739) -- (0.130,0.746) -- (0.134,0.747) -- (0.136,0.748) -- (0.136,0.748) -- (0.136,0.749) -- (0.138,0.750) -- (0.140,0.752) -- (0.144,0.757) -- (0.144,0.757) -- (0.145,0.759) -- (0.144,0.759) -- (0.144,0.761) -- (0.144,0.762) -- (0.146,0.765) -- (0.150,0.768) -- (0.150,0.768) -- (0.157,0.772) -- (0.165,0.778) -- (0.175,0.784) -- (0.183,0.786) -- (0.187,0.787) -- (0.198,0.788) -- (0.205,0.792) -- (0.212,0.795) -- (0.220,0.799) -- (0.222,0.800) -- (0.234,0.803) -- (0.242,0.804) -- (0.250,0.807) -- (0.259,0.811) -- (0.264,0.814) -- (0.271,0.815) -- (0.278,0.816) -- (0.282,0.817) -- (0.282,0.817) -- (0.283,0.818) -- (0.284,0.819) -- (0.285,0.816) -- (0.287,0.815) -- (0.287,0.815) -- (0.297,0.808) -- (0.297,0.808) -- (0.316,0.806) -- (0.321,0.801) -- (0.327,0.797) -- (0.335,0.793) -- (0.348,0.786) -- (0.354,0.783) -- (0.358,0.781) -- (0.366,0.775) -- (0.373,0.774) -- (0.380,0.773) -- (0.383,0.773) -- (0.388,0.771) -- (0.388,0.771) -- (0.405,0.769) -- (0.408,0.770) -- (0.409,0.770) -- (0.410,0.770) -- (0.412,0.771) -- (0.420,0.769) -- (0.427,0.769) -- (0.435,0.768) -- (0.439,0.766) -- (0.451,0.756) -- (0.455,0.754) -- (0.463,0.749) -- (0.472,0.741) -- (0.478,0.736) -- (0.480,0.733) -- (0.489,0.726) -- (0.493,0.725) -- (0.502,0.722) -- (0.509,0.720) -- (0.513,0.718) -- (0.528,0.714) -- (0.533,0.715) -- (0.535,0.717) -- (0.539,0.717) -- (0.544,0.715) -- (0.544,0.715) -- (0.560,0.708) -- (0.561,0.707) -- (0.573,0.700) -- (0.577,0.696) -- (0.582,0.690) -- (0.586,0.686) -- (0.586,0.686) -- (0.600,0.677) -- (0.603,0.674) -- (0.603,0.674) -- (0.613,0.666) -- (0.615,0.665) -- (0.617,0.663) -- (0.618,0.663) -- (0.618,0.663) -- (0.624,0.661) -- (0.636,0.657) -- (0.643,0.654) -- (0.651,0.648) -- (0.653,0.647) -- (0.664,0.640) -- (0.672,0.638) -- (0.680,0.635) -- (0.687,0.631) -- (0.694,0.627) -- (0.700,0.624) -- (0.707,0.623) -- (0.712,0.623) -- (0.719,0.618) -- (0.728,0.613) -- (0.734,0.611) -- (0.741,0.607) -- (0.746,0.606) -- (0.751,0.604) -- (0.761,0.597) -- (0.768,0.591) -- (0.774,0.586) -- (0.778,0.585) -- (0.778,0.585) -- (0.788,0.578) -- (0.795,0.568) -- (0.803,0.562) -- (0.806,0.561) -- (0.816,0.554) -- (0.818,0.550) -- (0.821,0.548) -- (0.831,0.537) -- (0.837,0.533) -- (0.844,0.527) -- (0.849,0.522) -- (0.852,0.518) -- (0.858,0.509) -- (0.860,0.506) -- (0.861,0.504) -- (0.862,0.499) -- (0.862,0.494) -- (0.865,0.488) -- (0.869,0.475) -- (0.869,0.473) -- (0.869,0.463) -- (0.872,0.451) -- (0.876,0.445) -- (0.878,0.436) -- (0.879,0.432) -- (0.879,0.422) -- (0.882,0.416) -- (0.884,0.413) -- (0.885,0.407) -- (0.885,0.407) -- (0.888,0.391) -- (0.889,0.389) -- (0.889,0.389) -- (0.889,0.389) -- (0.891,0.384) -- (0.893,0.377) -- (0.893,0.372) -- (0.895,0.368) -- (0.898,0.357) -- (0.896,0.349) -- (0.895,0.339) -- (0.895,0.332) -- (0.894,0.323) -- (0.894,0.323) -- (0.893,0.308) -- (0.892,0.306) -- (0.888,0.295) -- (0.888,0.290) -- (0.888,0.290) -- (0.889,0.274) -- (0.888,0.269) -- (0.888,0.256) -- (0.887,0.254) -- (0.889,0.250) -- (0.889,0.247) -- (0.893,0.230) -- (0.893,0.223) -- (0.894,0.213) -- (0.894,0.210) -- (0.895,0.203) -- (0.899,0.192) -- (0.900,0.189) -- (0.897,0.183) -- (0.897,0.181) -- (0.897,0.181) -- (0.897,0.181) -- (0.897,0.181) -- (0.897,0.181) -- (0.897,0.181) -- (0.897,0.181) -- (0.897,0.181) -- (0.897,0.181);
\fill[black!45] (0.101,0.622) circle (0.025);
\draw[-{Stealth[length=1.6pt,width=1.8pt]}, black!45, line width=0.5pt] (0.101,0.622) -- (0.101,0.732);
\fill[red!70!black] (0.897,0.181) circle (0.025);
\draw[-{Stealth[length=1.6pt,width=1.8pt]}, red!70!black, line width=0.6pt] (0.897,0.181) -- (0.885,0.072);
\node[font=\fontsize{4}{4}\selectfont, inner sep=0.4pt, fill=white, fill opacity=0.8, text opacity=1, anchor=south west] at (0.116,0.637) {1};
\fill[black] (0.101,0.622) circle (0.012);
\node[font=\fontsize{4}{4}\selectfont, inner sep=0.4pt, fill=white, fill opacity=0.8, text opacity=1, anchor=south west] at (0.122,0.719) {2};
\fill[black] (0.107,0.704) circle (0.012);
\node[font=\fontsize{4}{4}\selectfont, inner sep=0.4pt, fill=white, fill opacity=0.8, text opacity=1, anchor=south west] at (0.504,0.741) {3};
\fill[black] (0.489,0.726) circle (0.012);
\node[font=\fontsize{4}{4}\selectfont, inner sep=0.4pt, fill=white, fill opacity=0.8, text opacity=1, anchor=south west] at (0.909,0.228) {4};
\fill[black] (0.894,0.213) circle (0.012);
\draw[black!60, line width=0.4pt] (0.060,0.060) -- (0.175,0.060) node[midway, above, font=\fontsize{4}{4}\selectfont, inner sep=0.5pt] {1\,m};
\end{tikzpicture}}}$\end{minipage}\par\sep
    \noindent\begin{minipage}[c]{0.5cm}\rotatebox{90}{\parbox{\dimexpr\fw+1pt\relax}{\centering\fontsize{6}{6.6}\selectfont Conditional search}}\end{minipage}%
    \begin{minipage}[c]{\dimexpr\columnwidth-0.5cm\relax}\raggedleft\setlength{\tabcolsep}{0.5pt}\renewcommand{\arraystretch}{0}%
      $\vcenter{\hbox{\begin{tabular}{@{}cccc@{}}\fr{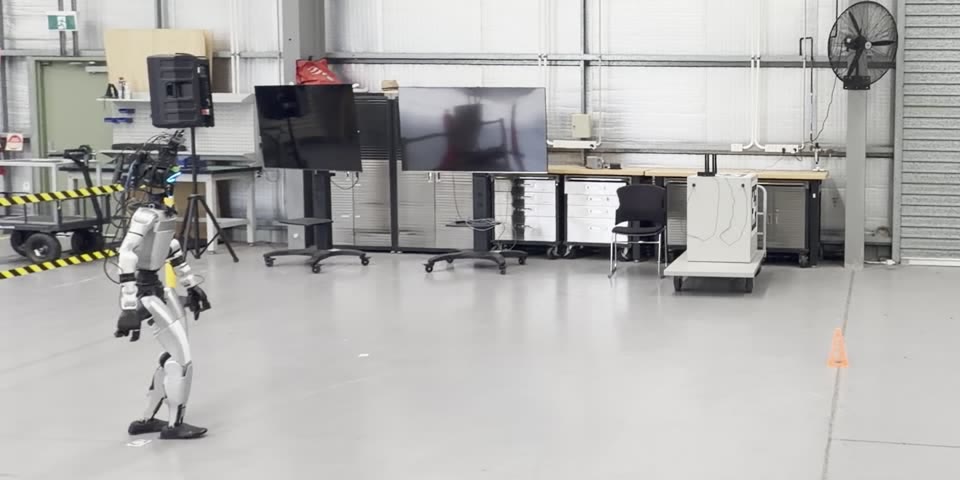} & \fr{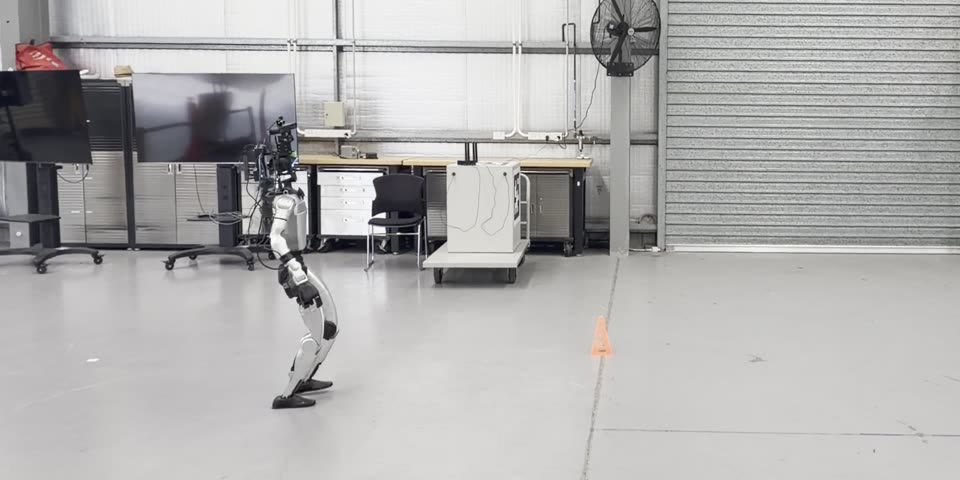} & \fr{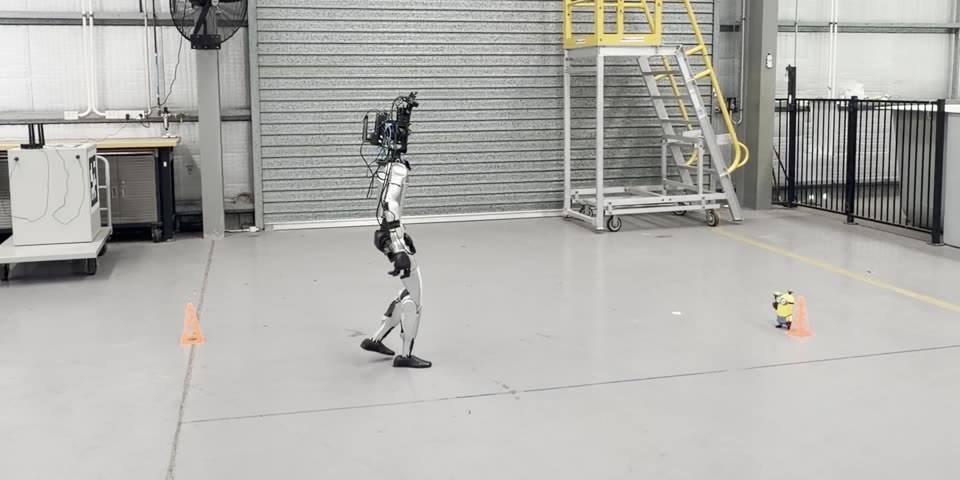} & \fr{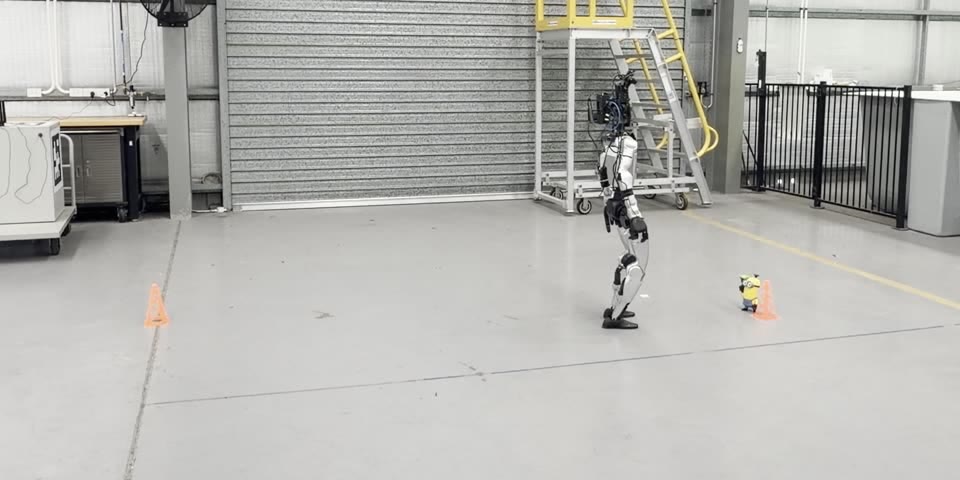} \\[1pt]
        \fr{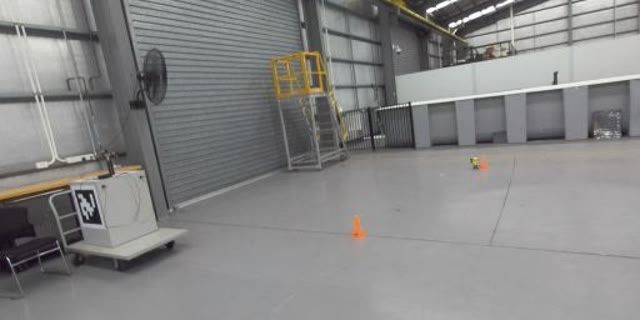} & \fr{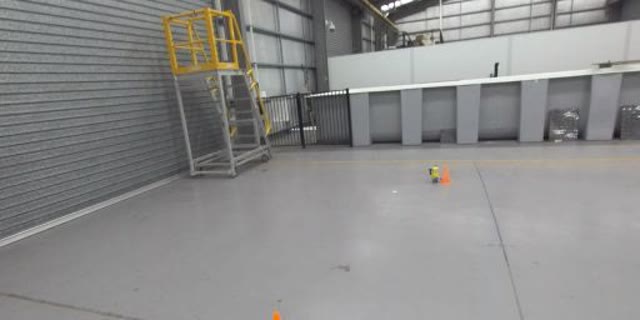} & \fr{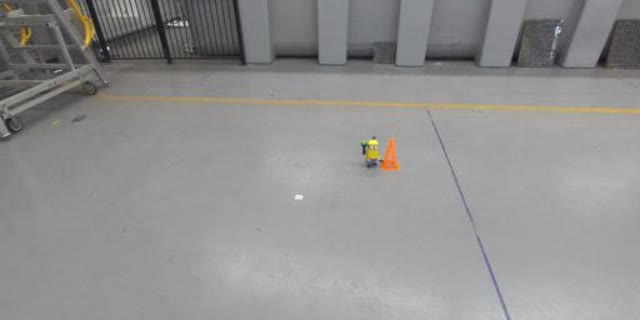} & \fr{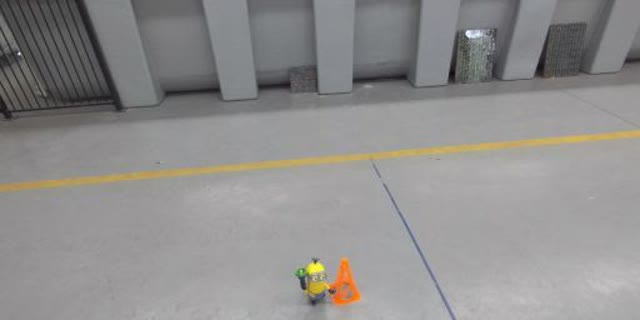}\end{tabular}}}$\hspace{2pt}%
      $\vcenter{\hbox{\begin{tikzpicture}[x=\trajw,y=\trajw]
\draw[black!25, line width=0.3pt] (0,0) rectangle (1,1);
\draw[blue!70!black, line width=0.6pt, line join=round] (0.489,0.100) -- (0.489,0.100) -- (0.489,0.100) -- (0.489,0.100) -- (0.489,0.100) -- (0.489,0.100) -- (0.491,0.102) -- (0.491,0.102) -- (0.493,0.103) -- (0.493,0.103) -- (0.493,0.103) -- (0.493,0.103) -- (0.493,0.103) -- (0.494,0.101) -- (0.494,0.102) -- (0.492,0.108) -- (0.493,0.114) -- (0.492,0.119) -- (0.493,0.134) -- (0.491,0.143) -- (0.488,0.157) -- (0.486,0.168) -- (0.486,0.178) -- (0.486,0.188) -- (0.483,0.195) -- (0.482,0.199) -- (0.477,0.214) -- (0.475,0.224) -- (0.475,0.224) -- (0.473,0.239) -- (0.474,0.243) -- (0.471,0.258) -- (0.468,0.268) -- (0.467,0.275) -- (0.467,0.275) -- (0.465,0.294) -- (0.463,0.296) -- (0.458,0.308) -- (0.456,0.317) -- (0.453,0.329) -- (0.453,0.339) -- (0.453,0.346) -- (0.452,0.355) -- (0.451,0.360) -- (0.449,0.379) -- (0.449,0.383) -- (0.449,0.383) -- (0.449,0.383) -- (0.449,0.383) -- (0.451,0.399) -- (0.451,0.399) -- (0.451,0.401) -- (0.451,0.406) -- (0.449,0.414) -- (0.453,0.422) -- (0.455,0.432) -- (0.456,0.442) -- (0.458,0.454) -- (0.460,0.463) -- (0.461,0.469) -- (0.464,0.482) -- (0.462,0.488) -- (0.463,0.497) -- (0.465,0.508) -- (0.465,0.513) -- (0.468,0.525) -- (0.469,0.534) -- (0.470,0.547) -- (0.470,0.555) -- (0.473,0.563) -- (0.475,0.574) -- (0.475,0.582) -- (0.475,0.594) -- (0.477,0.601) -- (0.478,0.606) -- (0.482,0.618) -- (0.484,0.625) -- (0.485,0.630) -- (0.488,0.645) -- (0.489,0.653) -- (0.492,0.662) -- (0.496,0.671) -- (0.497,0.676) -- (0.499,0.685) -- (0.501,0.697) -- (0.502,0.702) -- (0.505,0.715) -- (0.510,0.723) -- (0.511,0.730) -- (0.513,0.739) -- (0.514,0.744) -- (0.514,0.757) -- (0.519,0.772) -- (0.522,0.780) -- (0.523,0.789) -- (0.524,0.792) -- (0.525,0.801) -- (0.526,0.813) -- (0.528,0.818) -- (0.533,0.830) -- (0.535,0.835) -- (0.538,0.849) -- (0.541,0.859) -- (0.541,0.859) -- (0.543,0.865) -- (0.543,0.865) -- (0.543,0.865) -- (0.546,0.874) -- (0.546,0.874) -- (0.547,0.876) -- (0.547,0.878) -- (0.547,0.882) -- (0.549,0.886) -- (0.551,0.890) -- (0.551,0.895) -- (0.551,0.900) -- (0.551,0.900) -- (0.551,0.900) -- (0.551,0.900) -- (0.551,0.900) -- (0.551,0.900) -- (0.551,0.900) -- (0.551,0.900) -- (0.551,0.900);
\fill[black!45] (0.489,0.100) circle (0.025);
\draw[-{Stealth[length=1.6pt,width=1.8pt]}, black!45, line width=0.5pt] (0.489,0.100) -- (0.489,0.210);
\fill[red!70!black] (0.551,0.900) circle (0.025);
\draw[-{Stealth[length=1.6pt,width=1.8pt]}, red!70!black, line width=0.6pt] (0.551,0.900) -- (0.593,1.002);
\node[font=\fontsize{4}{4}\selectfont, inner sep=0.4pt, fill=white, fill opacity=0.8, text opacity=1, anchor=south west] at (0.500,0.188) {1};
\fill[black] (0.485,0.173) circle (0.012);
\node[font=\fontsize{4}{4}\selectfont, inner sep=0.4pt, fill=white, fill opacity=0.8, text opacity=1, anchor=south west] at (0.466,0.416) {2};
\fill[black] (0.451,0.401) circle (0.012);
\node[font=\fontsize{4}{4}\selectfont, inner sep=0.4pt, fill=white, fill opacity=0.8, text opacity=1, anchor=south west] at (0.520,0.725) {3};
\fill[black] (0.505,0.710) circle (0.012);
\node[font=\fontsize{4}{4}\selectfont, inner sep=0.4pt, fill=white, fill opacity=0.8, text opacity=1, anchor=south west] at (0.566,0.915) {4};
\fill[black] (0.551,0.900) circle (0.012);
\draw[black!60, line width=0.4pt] (0.816,0.060) -- (0.940,0.060) node[midway, above, font=\fontsize{4}{4}\selectfont, inner sep=0.5pt] {1\,m};
\end{tikzpicture}}}$\end{minipage}\par\sep
    \noindent\begin{minipage}[c]{0.5cm}\rotatebox{90}{\parbox{\dimexpr\fw+1pt\relax}{\centering\fontsize{6}{6.6}\selectfont Beyond line of sight}}\end{minipage}%
    \begin{minipage}[c]{\dimexpr\columnwidth-0.5cm\relax}\raggedleft\setlength{\tabcolsep}{0.5pt}\renewcommand{\arraystretch}{0}%
      $\vcenter{\hbox{\begin{tabular}{@{}cccc@{}}\fr{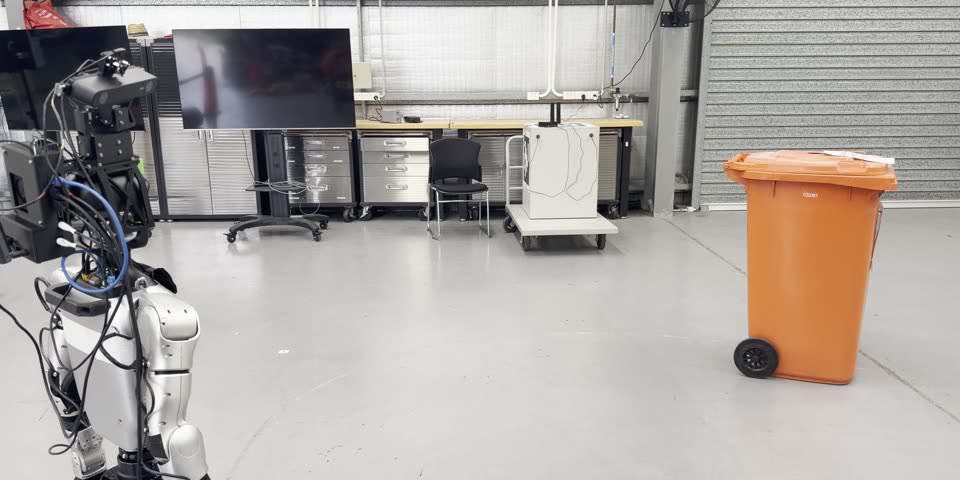} & \fr{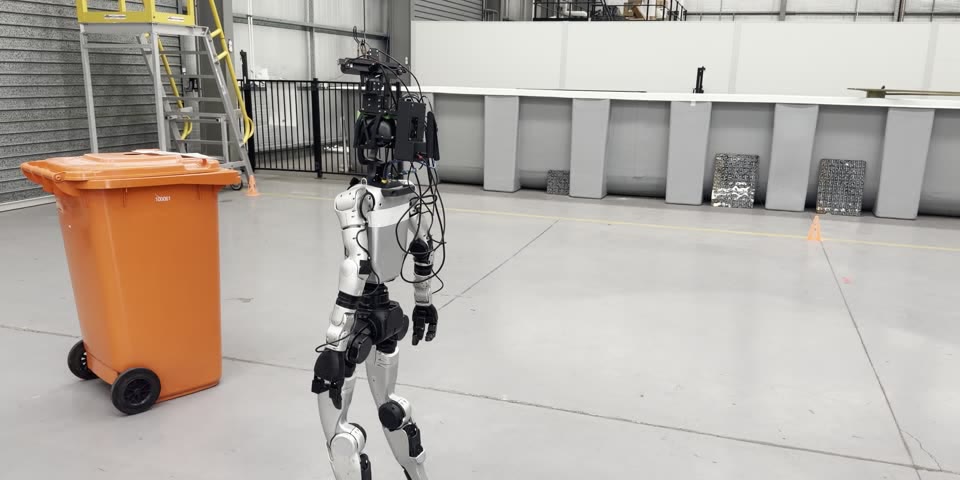} & \fr{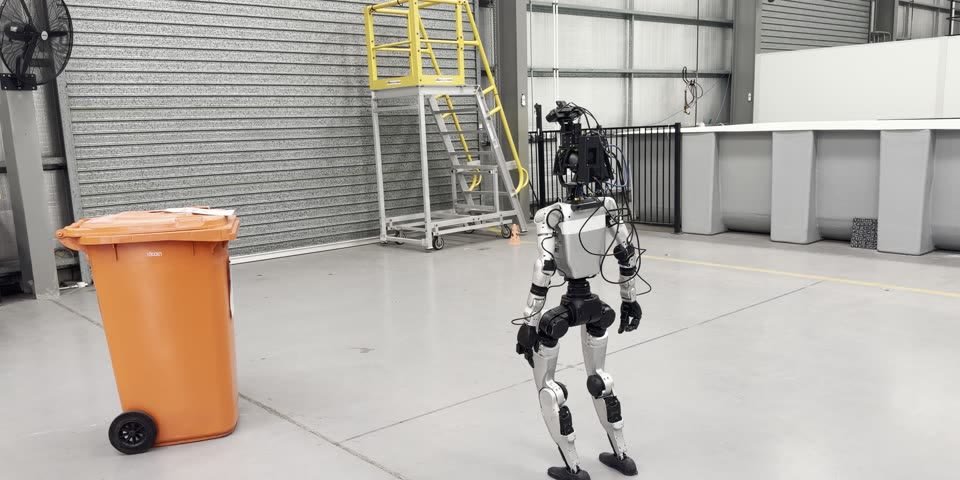} & \fr{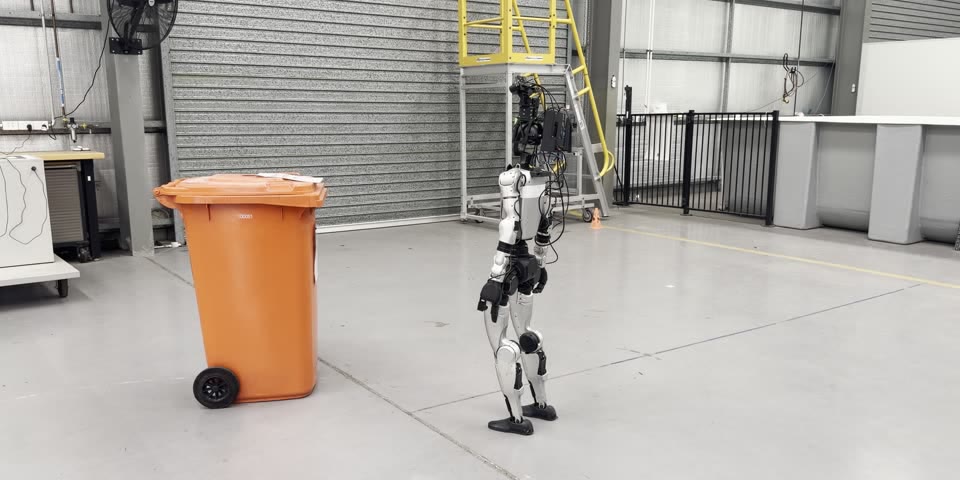} \\[1pt]
        \fr{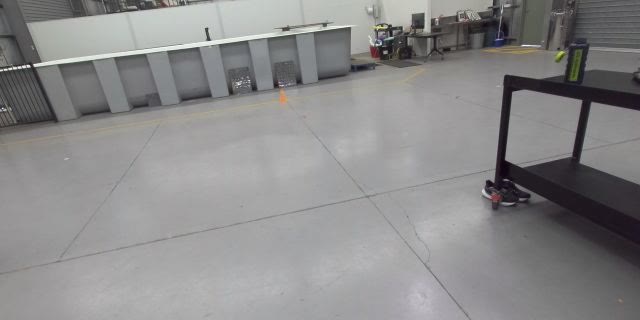} & \fr{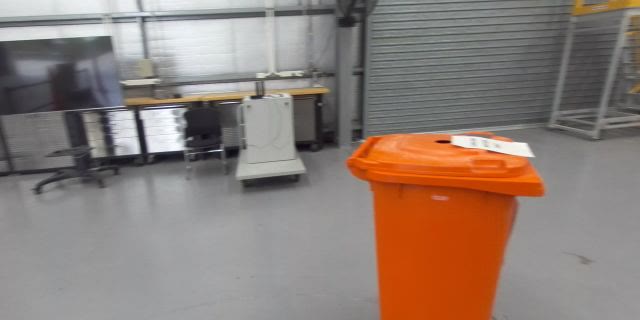} & \fr{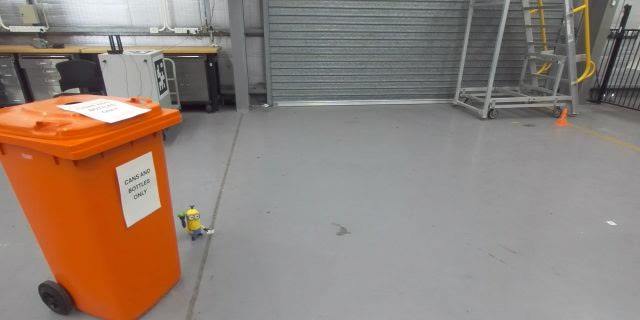} & \fr{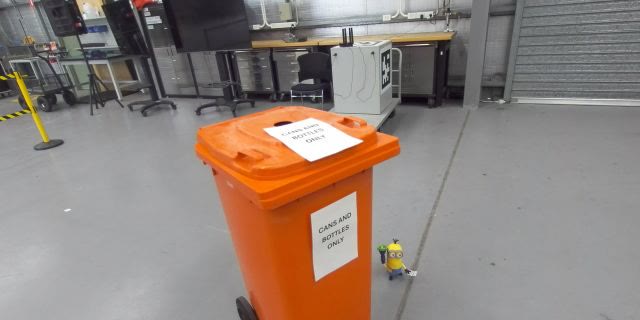}\end{tabular}}}$\hspace{2pt}%
      $\vcenter{\hbox{\begin{tikzpicture}[x=\trajw,y=\trajw]
\draw[black!25, line width=0.3pt] (0,0) rectangle (1,1);
\draw[blue!70!black, line width=0.6pt, line join=round] (0.165,0.100) -- (0.165,0.100) -- (0.165,0.100) -- (0.169,0.100) -- (0.169,0.104) -- (0.177,0.108) -- (0.185,0.109) -- (0.193,0.117) -- (0.199,0.119) -- (0.201,0.121) -- (0.201,0.125) -- (0.202,0.131) -- (0.206,0.144) -- (0.219,0.154) -- (0.221,0.160) -- (0.232,0.188) -- (0.246,0.203) -- (0.255,0.217) -- (0.261,0.232) -- (0.266,0.246) -- (0.275,0.264) -- (0.287,0.281) -- (0.292,0.291) -- (0.298,0.305) -- (0.302,0.313) -- (0.307,0.335) -- (0.320,0.350) -- (0.330,0.368) -- (0.331,0.378) -- (0.341,0.397) -- (0.344,0.417) -- (0.351,0.433) -- (0.355,0.437) -- (0.364,0.455) -- (0.370,0.470) -- (0.375,0.492) -- (0.381,0.502) -- (0.384,0.510) -- (0.398,0.533) -- (0.401,0.541) -- (0.403,0.551) -- (0.409,0.549) -- (0.407,0.555) -- (0.407,0.555) -- (0.417,0.557) -- (0.415,0.555) -- (0.415,0.555) -- (0.408,0.565) -- (0.402,0.567) -- (0.398,0.567) -- (0.398,0.567) -- (0.398,0.567) -- (0.398,0.567) -- (0.398,0.567) -- (0.398,0.567) -- (0.398,0.567) -- (0.398,0.567) -- (0.398,0.567) -- (0.398,0.567) -- (0.384,0.588) -- (0.384,0.588) -- (0.383,0.592) -- (0.380,0.588) -- (0.383,0.592) -- (0.383,0.600) -- (0.377,0.598) -- (0.375,0.604) -- (0.375,0.608) -- (0.367,0.600) -- (0.365,0.602) -- (0.359,0.607) -- (0.359,0.599) -- (0.357,0.597) -- (0.343,0.599) -- (0.343,0.595) -- (0.348,0.587) -- (0.338,0.589) -- (0.344,0.583) -- (0.344,0.583) -- (0.344,0.583) -- (0.344,0.583) -- (0.344,0.583) -- (0.344,0.583) -- (0.344,0.583) -- (0.344,0.583) -- (0.344,0.583) -- (0.344,0.583) -- (0.330,0.568) -- (0.330,0.568) -- (0.330,0.568) -- (0.330,0.568) -- (0.330,0.564) -- (0.330,0.564) -- (0.322,0.564) -- (0.321,0.562) -- (0.329,0.558) -- (0.321,0.550) -- (0.319,0.544) -- (0.331,0.544) -- (0.329,0.538) -- (0.334,0.534) -- (0.342,0.535) -- (0.346,0.535) -- (0.346,0.523) -- (0.352,0.529) -- (0.360,0.525) -- (0.364,0.525) -- (0.370,0.532) -- (0.370,0.532) -- (0.370,0.532) -- (0.370,0.532) -- (0.370,0.532) -- (0.370,0.532) -- (0.370,0.532) -- (0.370,0.532) -- (0.370,0.532) -- (0.370,0.532) -- (0.390,0.532) -- (0.390,0.532) -- (0.390,0.532) -- (0.390,0.532) -- (0.390,0.532) -- (0.392,0.531) -- (0.398,0.529) -- (0.404,0.535) -- (0.408,0.535) -- (0.411,0.539) -- (0.413,0.541) -- (0.417,0.541) -- (0.421,0.546) -- (0.425,0.546) -- (0.439,0.560) -- (0.445,0.558) -- (0.460,0.571) -- (0.478,0.578) -- (0.484,0.580) -- (0.514,0.591) -- (0.519,0.597) -- (0.539,0.610) -- (0.553,0.616) -- (0.570,0.623) -- (0.580,0.629) -- (0.592,0.642) -- (0.608,0.646) -- (0.621,0.653) -- (0.639,0.660) -- (0.653,0.670) -- (0.666,0.681) -- (0.682,0.693) -- (0.694,0.702) -- (0.709,0.710) -- (0.715,0.716) -- (0.729,0.723) -- (0.749,0.732) -- (0.762,0.738) -- (0.776,0.749) -- (0.787,0.761) -- (0.801,0.772) -- (0.817,0.780) -- (0.827,0.783) -- (0.827,0.787) -- (0.829,0.789) -- (0.833,0.785) -- (0.829,0.789) -- (0.828,0.793) -- (0.834,0.791) -- (0.833,0.789) -- (0.826,0.791) -- (0.826,0.791) -- (0.828,0.801) -- (0.828,0.801) -- (0.818,0.806) -- (0.818,0.806) -- (0.818,0.806) -- (0.818,0.806) -- (0.818,0.806) -- (0.818,0.806) -- (0.818,0.806) -- (0.818,0.806) -- (0.818,0.806) -- (0.818,0.806) -- (0.795,0.827) -- (0.795,0.827) -- (0.795,0.827) -- (0.791,0.831) -- (0.787,0.835) -- (0.774,0.847) -- (0.756,0.868) -- (0.733,0.885) -- (0.717,0.893) -- (0.700,0.900) -- (0.700,0.900) -- (0.700,0.900) -- (0.700,0.900) -- (0.700,0.900) -- (0.700,0.900) -- (0.700,0.900) -- (0.700,0.900) -- (0.700,0.900) -- (0.700,0.900) -- (0.700,0.900);
\fill[black!45] (0.165,0.100) circle (0.025);
\draw[-{Stealth[length=1.6pt,width=1.8pt]}, black!45, line width=0.5pt] (0.165,0.100) -- (0.165,0.210);
\fill[red!70!black] (0.700,0.900) circle (0.025);
\draw[-{Stealth[length=1.6pt,width=1.8pt]}, red!70!black, line width=0.6pt] (0.700,0.900) -- (0.607,0.959);
\node[font=\fontsize{4}{4}\selectfont, inner sep=0.4pt, fill=white, fill opacity=0.8, text opacity=1, anchor=south west] at (0.180,0.115) {1};
\fill[black] (0.165,0.100) circle (0.012);
\node[font=\fontsize{4}{4}\selectfont, inner sep=0.4pt, fill=white, fill opacity=0.8, text opacity=1, anchor=south west] at (0.413,0.582) {2};
\fill[black] (0.398,0.567) circle (0.012);
\node[font=\fontsize{4}{4}\selectfont, inner sep=0.4pt, fill=white, fill opacity=0.8, text opacity=1, anchor=south west] at (0.833,0.821) {3};
\fill[black] (0.818,0.806) circle (0.012);
\node[font=\fontsize{4}{4}\selectfont, inner sep=0.4pt, fill=white, fill opacity=0.8, text opacity=1, anchor=south west] at (0.715,0.915) {4};
\fill[black] (0.700,0.900) circle (0.012);
\draw[black!60, line width=0.4pt] (0.657,0.060) -- (0.940,0.060) node[midway, above, font=\fontsize{4}{4}\selectfont, inner sep=0.5pt] {1\,m};
\end{tikzpicture}}}$\end{minipage}\par\sep
    \noindent\begin{minipage}[c]{0.5cm}\rotatebox{90}{\parbox{\dimexpr\fw+1pt\relax}{\centering\fontsize{6}{6.6}\selectfont Turn on a sign}}\end{minipage}%
    \begin{minipage}[c]{\dimexpr\columnwidth-0.5cm\relax}\raggedleft\setlength{\tabcolsep}{0.5pt}\renewcommand{\arraystretch}{0}%
      $\vcenter{\hbox{\begin{tabular}{@{}cccc@{}}\fr{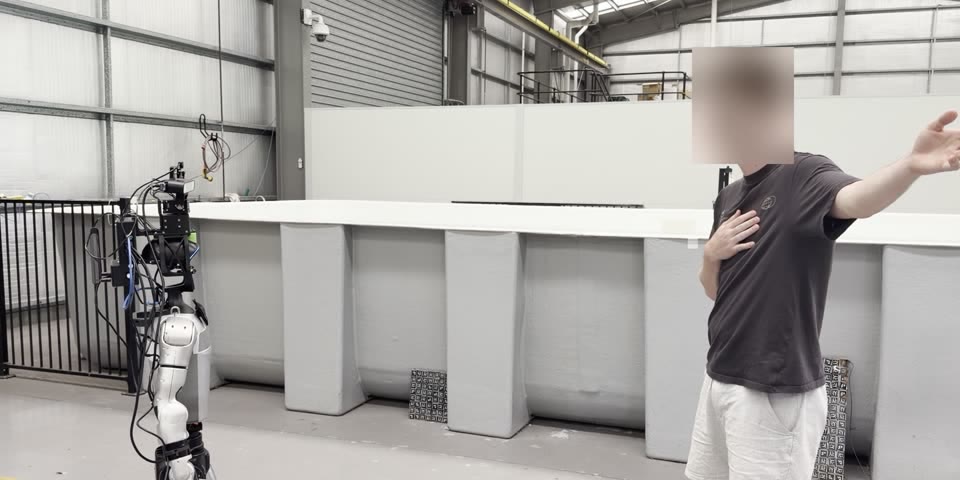} & \fr{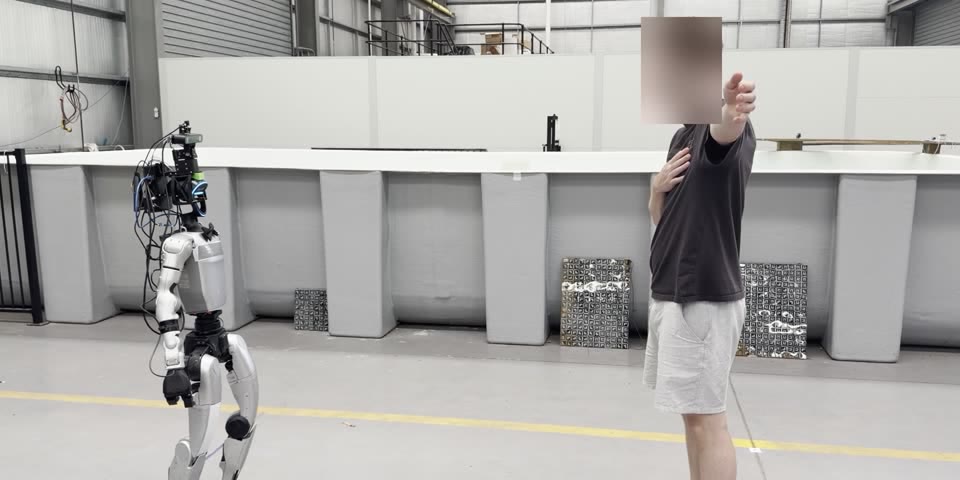} & \fr{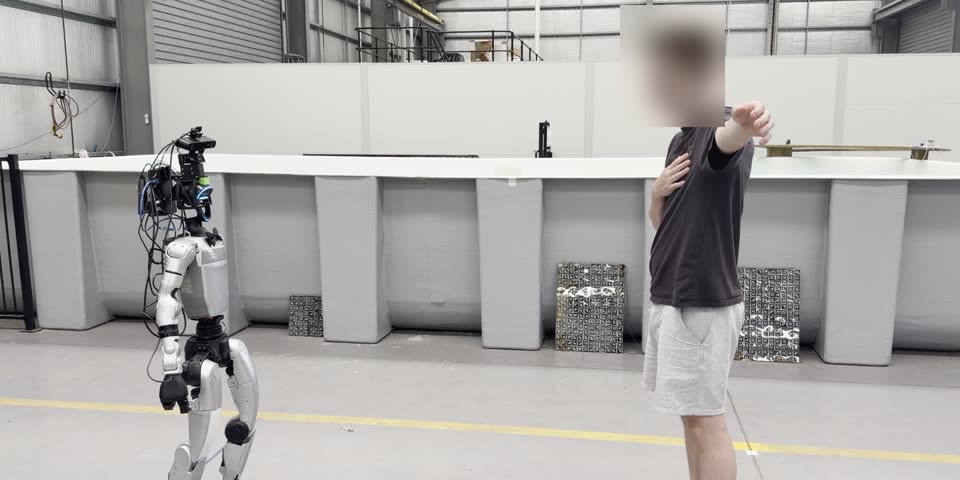} & \fr{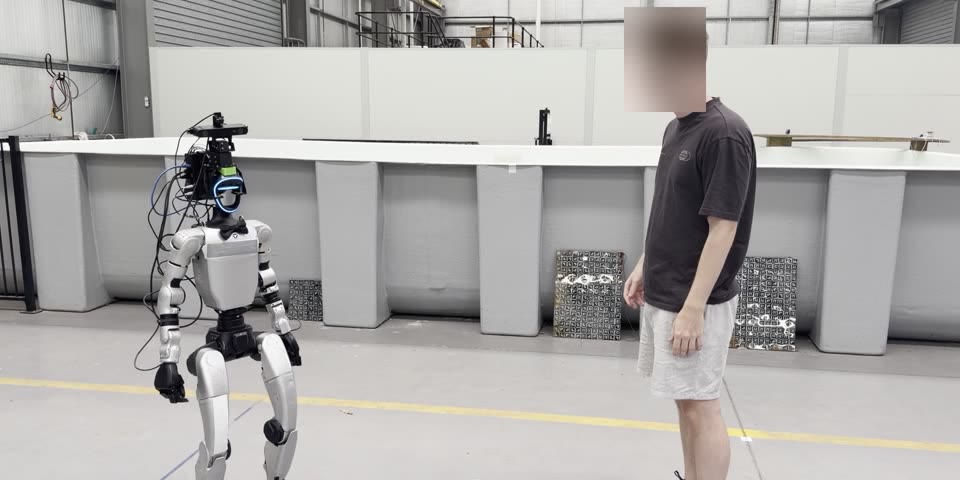} \\[1pt]
        \fr{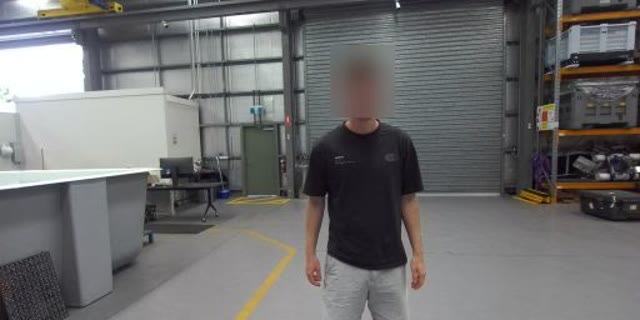} & \fr{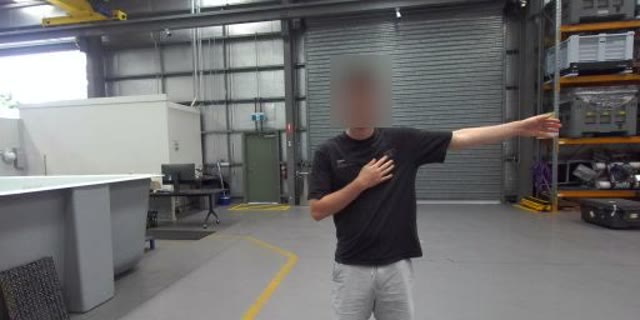} & \fr{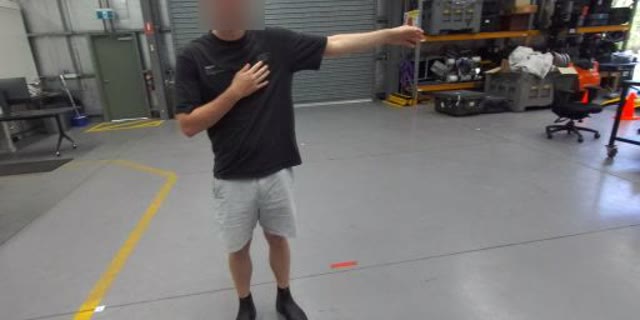} & \fr{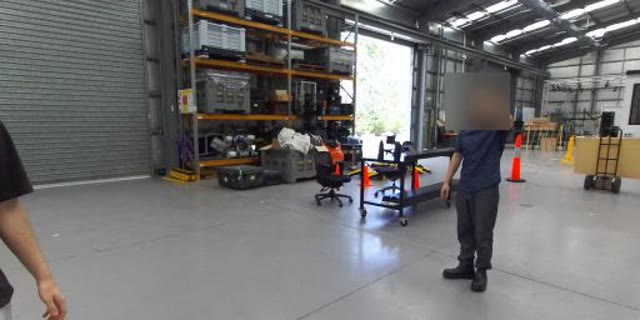}\end{tabular}}}$\hspace{2pt}%
      $\vcenter{\hbox{\begin{tikzpicture}[x=\trajw,y=\trajw]
\draw[black!25, line width=0.3pt] (0,0) rectangle (1,1);
\fill[black!45] (0.5,0.5) circle (0.025);
\draw[-{Stealth[length=2pt,width=2.2pt]}, black!45, line width=0.6pt] (0.5,0.5) -- ++(90.0:0.32);
\draw[-{Stealth[length=2pt,width=2.2pt]}, red!70!black, line width=0.7pt] (0.5,0.5) -- ++(51.5:0.32);
\draw[-{Stealth[length=1.6pt,width=1.8pt]}, blue!70!black, line width=0.6pt] ([shift=(90.0:0.22)]0.5,0.5) arc[start angle=90.0, end angle=55.5, radius=0.22];
\node[font=\fontsize{5}{5}\selectfont, text=blue!70!black] at (0.74,0.84) {--38\textdegree};
\node[font=\fontsize{4}{4}\selectfont, text=black!60, anchor=south] at (0.5,0.04) {turn on the spot};
\end{tikzpicture}}}$\end{minipage}\par\sep
    \noindent\begin{minipage}[c]{0.5cm}\rotatebox{90}{\parbox{\dimexpr\fw+1pt\relax}{\centering\fontsize{6}{6.6}\selectfont Thermal anomaly}}\end{minipage}%
    \begin{minipage}[c]{\dimexpr\columnwidth-0.5cm\relax}\raggedleft\setlength{\tabcolsep}{0.5pt}\renewcommand{\arraystretch}{0}%
      $\vcenter{\hbox{\begin{tabular}{@{}cccc@{}}\fr{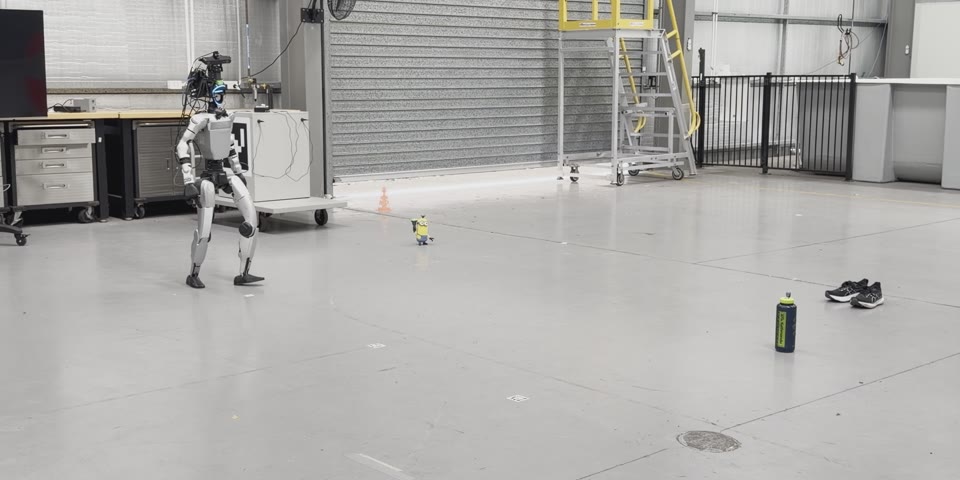} & \fr{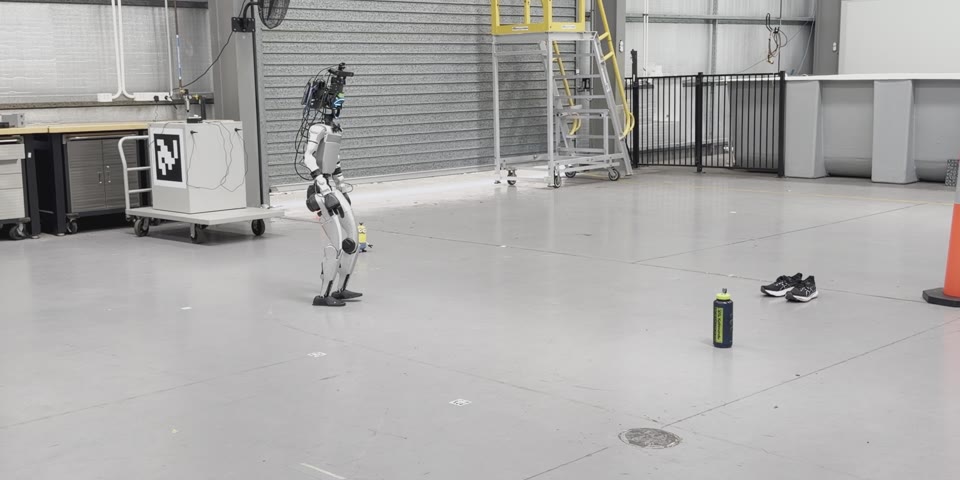} & \fr{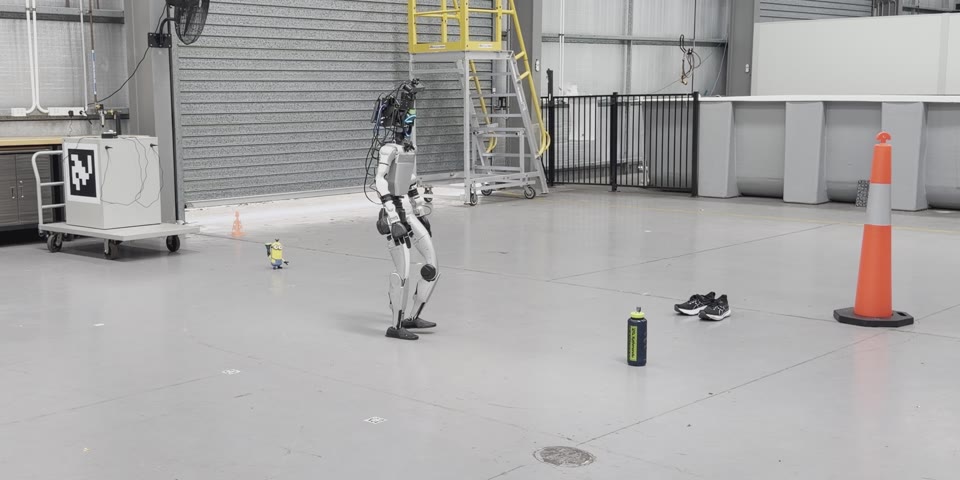} & \fr{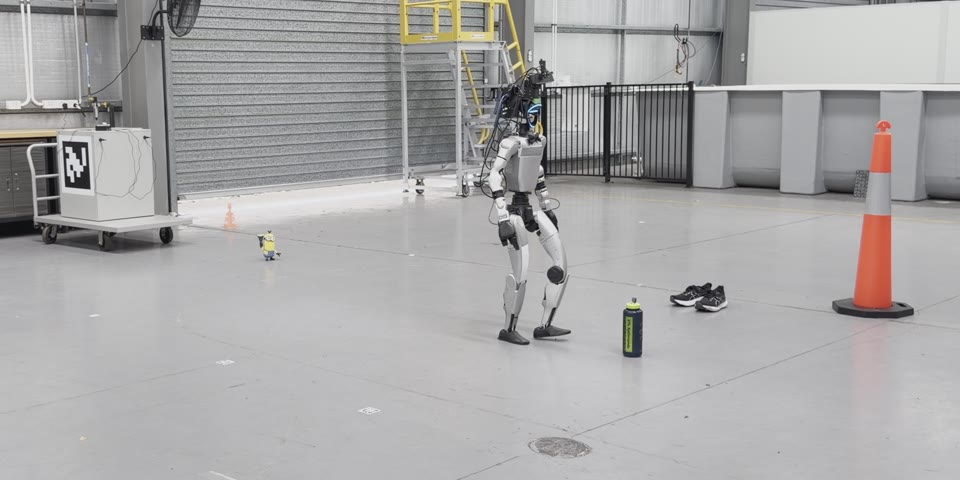} \\[1pt]
        \fr{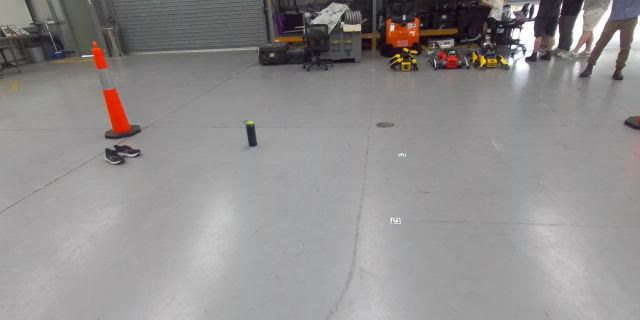} & \fr{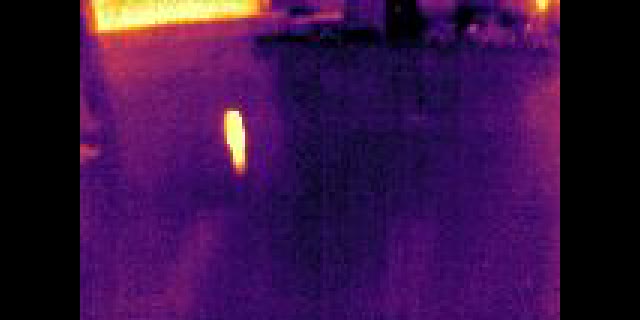} & \fr{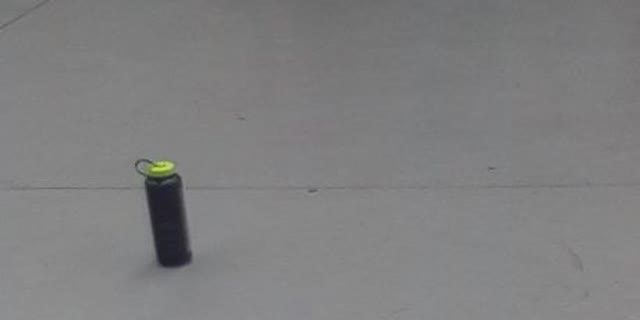} & \fr{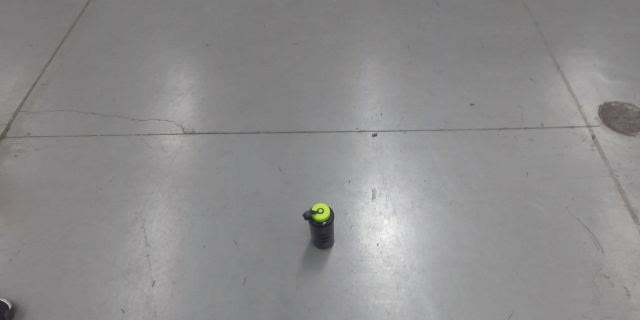}\end{tabular}}}$\hspace{2pt}%
      $\vcenter{\hbox{\begin{tikzpicture}[x=\trajw,y=\trajw]
\draw[black!25, line width=0.3pt] (0,0) rectangle (1,1);
\draw[blue!70!black, line width=0.6pt, line join=round] (0.100,0.103) -- (0.100,0.103) -- (0.102,0.104) -- (0.103,0.108) -- (0.106,0.120) -- (0.109,0.125) -- (0.124,0.138) -- (0.136,0.165) -- (0.146,0.181) -- (0.166,0.201) -- (0.181,0.214) -- (0.191,0.223) -- (0.204,0.251) -- (0.218,0.270) -- (0.222,0.279) -- (0.248,0.306) -- (0.261,0.327) -- (0.268,0.341) -- (0.273,0.354) -- (0.284,0.378) -- (0.297,0.399) -- (0.305,0.418) -- (0.307,0.435) -- (0.314,0.446) -- (0.318,0.449) -- (0.348,0.464) -- (0.365,0.479) -- (0.383,0.497) -- (0.398,0.510) -- (0.417,0.522) -- (0.431,0.530) -- (0.452,0.544) -- (0.460,0.552) -- (0.472,0.570) -- (0.496,0.595) -- (0.511,0.607) -- (0.521,0.617) -- (0.530,0.629) -- (0.530,0.629) -- (0.542,0.647) -- (0.554,0.654) -- (0.576,0.671) -- (0.583,0.676) -- (0.591,0.684) -- (0.609,0.702) -- (0.616,0.707) -- (0.638,0.724) -- (0.641,0.729) -- (0.656,0.742) -- (0.670,0.751) -- (0.677,0.756) -- (0.696,0.767) -- (0.711,0.780) -- (0.716,0.787) -- (0.730,0.796) -- (0.742,0.803) -- (0.753,0.807) -- (0.766,0.818) -- (0.769,0.824) -- (0.791,0.835) -- (0.802,0.838) -- (0.823,0.848) -- (0.838,0.855) -- (0.847,0.860) -- (0.866,0.872) -- (0.882,0.879) -- (0.889,0.883) -- (0.900,0.897) -- (0.900,0.897) -- (0.900,0.897) -- (0.900,0.897) -- (0.900,0.897) -- (0.900,0.897) -- (0.900,0.897) -- (0.900,0.897) -- (0.900,0.897) -- (0.900,0.897) -- (0.900,0.897);
\fill[black!45] (0.100,0.103) circle (0.025);
\draw[-{Stealth[length=1.6pt,width=1.8pt]}, black!45, line width=0.5pt] (0.100,0.103) -- (0.100,0.213);
\fill[red!70!black] (0.900,0.897) circle (0.025);
\draw[-{Stealth[length=1.6pt,width=1.8pt]}, red!70!black, line width=0.6pt] (0.900,0.897) -- (0.997,0.949);
\node[font=\fontsize{4}{4}\selectfont, inner sep=0.4pt, fill=white, fill opacity=0.8, text opacity=1, anchor=south west] at (0.181,0.216) {1};
\fill[black] (0.166,0.201) circle (0.012);
\node[font=\fontsize{4}{4}\selectfont, inner sep=0.4pt, fill=white, fill opacity=0.8, text opacity=1, anchor=south west] at (0.333,0.464) {2};
\fill[black] (0.318,0.449) circle (0.012);
\node[font=\fontsize{4}{4}\selectfont, inner sep=0.4pt, fill=white, fill opacity=0.8, text opacity=1, anchor=south west] at (0.557,0.662) {3};
\fill[black] (0.542,0.647) circle (0.012);
\node[font=\fontsize{4}{4}\selectfont, inner sep=0.4pt, fill=white, fill opacity=0.8, text opacity=1, anchor=south west] at (0.745,0.811) {4};
\fill[black] (0.730,0.796) circle (0.012);
\draw[black!60, line width=0.4pt] (0.662,0.060) -- (0.940,0.060) node[midway, above, font=\fontsize{4}{4}\selectfont, inner sep=0.5pt] {1\,m};
\end{tikzpicture}}}$\end{minipage}\par
  \vspace{2pt}
  \caption{Frames from the trials, left to right in time: for each trial, a third-person view (top row) and the robot's own camera at about the same moments (bottom row), and on the right the robot's path from its odometry, seen from above with the start heading up. Follow and stop: ``start and stop following the person at hand signals''. Conditional search: ``go to cone beside the minion''. Beyond the line of sight: ``find the minion''. Turn on a sign: learn to turn on a sign with one demonstration. Thermal anomaly: ``find any thermal anomaly''. ReSOAR demonstrated strong capabilities in finishing these tasks with occasional failures.}
  \label{fig:trials}
\end{figure}
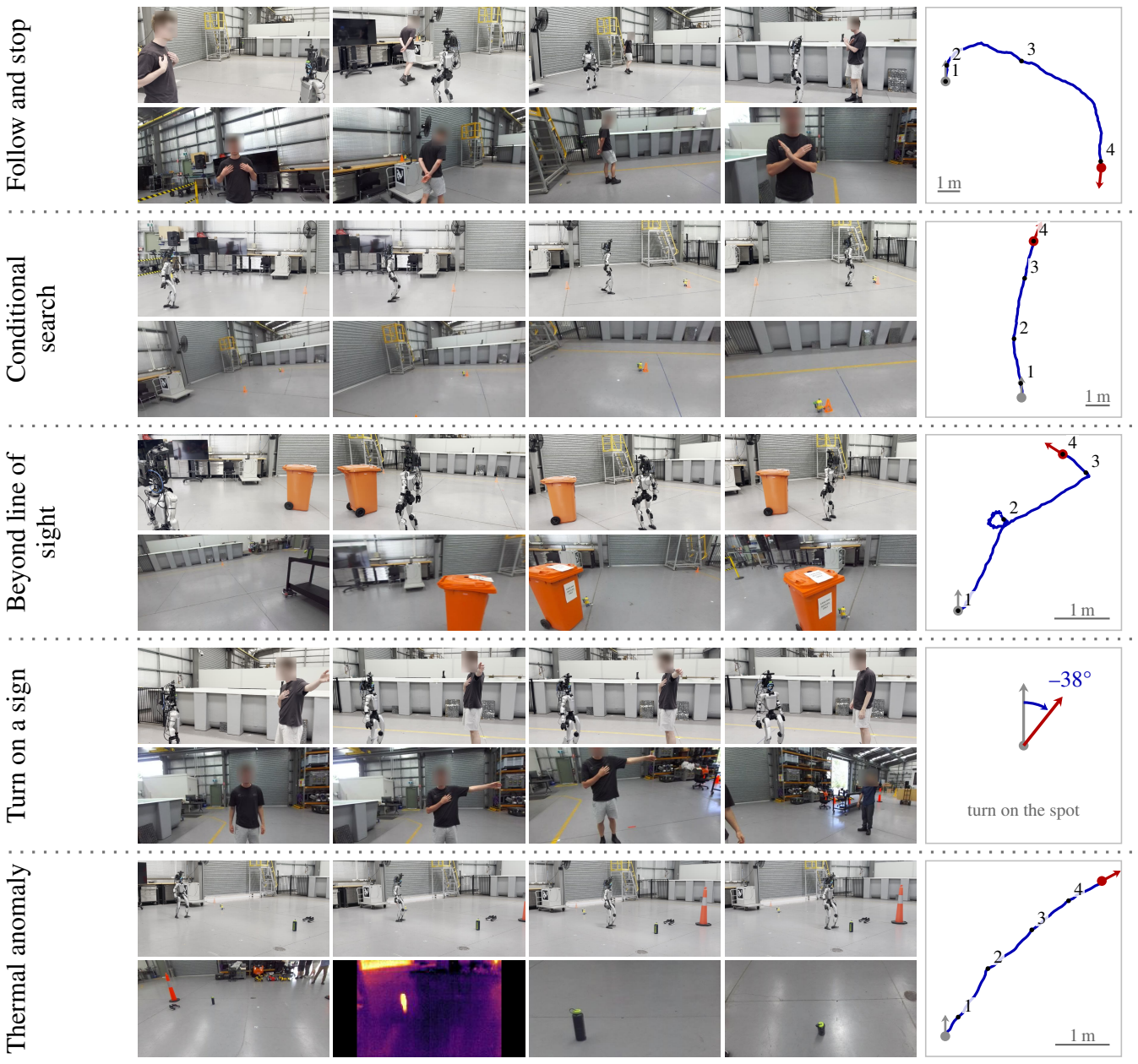

\subsubsection{From an instruction to a behavior}
\label{sec:acquire}
Together, these components let the robot acquire new behaviors from instructions in two ways. A \emph{new thing to notice}, such as the signs in the running example, becomes a reflex. The chat brain specifies what to watch and describes each sign, the builder writes a single loop for it, and the reflex starts immediately and is saved. The person may also show the sign once: the chat brain then takes a picture, writes the sign's description from what it sees, and keeps the picture with a memory note. This costs one chat turn and one builder call. A \emph{new thing to do}, such as ``find my keys and walk to them'', becomes a graph of the tested \code{find} and \code{walk\_to} skills, which use the fast decision model to locate the keys from the words alone; anything the skills do not cover is compiled from natural language. This costs one chat turn and one planner turn.

\section{Evaluation}
We evaluate \sys{} on a walking humanoid in tasks that combine navigation, search and interaction with a person, guided by three questions.
(Q1)~How quickly does the robot react to a person's sign when no LLM is involved in the reaction?
(Q2)~Can task graphs written by the planner handle tasks with conditions and spatial constraints that no single skill covers?
(Q3)~Can instructions give the robot new behaviors?

\subsection{Setup}
\label{sec:setup}
We mounted Razmo on a Unitree G1 humanoid (Sec.~\ref{sec:head}). The framework ran on a computer on the robot's local network and reached Razmo's MCP server over it; the fast decision model and the LLMs were reached over the internet. The chat brain, the planner and the builder all used Gemini~4 Argon with low reasoning effort, and the fast decision model was Jev. The tasks took place in an indoor high-bay hall. For each session we recorded the head's camera images, the plans and their changes, every step's trace and the timing of every model and robot call.

\subsection{Tasks}
\label{sec:tasks}
Table~\ref{tab:tasks} lists the five task families, each set up through instructions only. \emph{Hand signals to actions} tests the path from a sign to the robot's body: three signs start a follow, stop it and turn the robot 45$^\circ$ to the right. \emph{Conditional search} asks for the red cone next to the minion while two red cones are present. In \emph{search beyond the line of sight}, the minion is hidden behind a bin, and the robot is not told where and must stay inside an area marked by four cones, a constraint the safety layer knows nothing about. \emph{Thermal search} asks for a thermal anomaly in the same area, which the color camera alone cannot see. Finally, in \emph{acquiring a reflex}, the robot is given a new sign through a prompt and a single demonstration and then uses it.

\begin{table}[t]
  \centering
  \caption{Task families and the person's instructions (lightly edited).}
  \label{tab:tasks}
  \footnotesize
  \begin{tabular}{@{}>{\raggedright}p{1.6cm}>{\raggedright}p{3.0cm}>{\raggedright\arraybackslash}p{3.1cm}@{}}
    \toprule
    Task & Example instruction & What it requires \tabularnewline
    \midrule
    Hand signals to actions & signs set up earlier: hands on the chest, crossed forearms, an arm out & a reflex, signals wired to steps and interrupts, preemption \tabularnewline
    Conditional search & ``Find and go to the small red cone next to the minion, stop 60\,cm in front of it'' & grounding a relation, rejecting a distractor \tabularnewline
    Search beyond line of sight & ``Find the minion (stop 60\,cm in front of it) within the area bounded by the red cones'' & active search with head and body, a spatial constraint \tabularnewline
    Thermal search & ``Can you find a thermal anomaly in the area of the red cones'' & combining the thermal and color cameras, zooming in \tabularnewline
    Acquiring a reflex & ``Add another signal: when I do this, do a 360 turn'', shown once & building and running a new reflex \tabularnewline
    \bottomrule
  \end{tabular}
\end{table}

\subsection{Results}
\label{sec:results}

\subsubsection{Responsiveness (Q1)}
Table~\ref{tab:latency} lists each component, and we distinguish how often the reflex looks (its \emph{refresh interval}) from how long the robot takes to react to a sign (its \emph{latency}). \emph{Refresh interval:} a reflex look is one atomic query: it sends two consecutive frames, 0.1\,s apart, to the hosted fast decision model, each as soon as it is fetched (about 0.1\,s), and answers only where the two checks agree. In the recorded sessions a pair of checks took 0.76\,s on average (median 0.69\,s), so with the 0.1\,s spacing a look takes about 0.86\,s. The reflex keeps two looks in flight, staggered by half a look, so a validated prediction becomes available every 0.43\,s; more looks in flight would shorten this further, at the cost of more model calls. \emph{Latency:} a sign waits for the next look to start, half a refresh interval on average, and then for that look to finish; because the look is already checked, the reflex signals on its first agreeing answer. After the signal, the interrupt action starts in under 3\,ms, and the first motion command reaches the robot 146\,ms later on average (at most 239\,ms), including communication. Adding these up, the robot reacts to a sign about 1.2\,s after it is made on average, and at most about 1.6\,s. Most of this is the model's round trip, which does not depend on the picture: calls without one take just as long (median 0.64\,s, $n=16$), so much of it is network and API overhead that a model on the head's computer would avoid. In the recorded sessions, an earlier version of the reflex scheduler let the two looks drift into step, which gave a fresh answer only every 0.64\,s (median) for a similar latency. The LLM calls are the slowest components but also the rarest: over the three sessions the chat brain and the planner were called 37 times in all, on events, against 686 fast-model calls in the background, so their seconds are paid once per task or event rather than in every reflex look. A reaction routed through the chat brain or the planner, however, would add an LLM call of 7--8\,s on average.

\begin{table}[t]
  \centering
  \caption{Latency of each component over the three recorded sessions, grouped by how often it is paid: recurring work in the background (orange), the reaction to a sign (red), and calls made only on events, a few times per task (blue). Rows marked est.\ are computed from the measured rows for the reflex design of Sec.~\ref{sec:results}.}
  \label{tab:latency}
  \footnotesize
  \newcommand{\lgrp}[2]{\multicolumn{4}{@{}l}{\textcolor{#1}{\rule[-0.25ex]{0.7ex}{1.7ex}\,\textbf{#2}}}\tabularnewline}
  \begin{tabular}{@{}>{\raggedright}p{4.3cm}rrr@{}}
    \toprule
    Component & Mean & Median & $n$ \tabularnewline
    \midrule
    \lgrp{latbg}{Recurring, in the background}
    Camera picture from the head (MCP) & 99\,ms & 81\,ms & 3999 \tabularnewline
    Head or base command (MCP) & 56\,ms & 35\,ms & 891 \tabularnewline
    Fast model round trip (hosted API) & 635\,ms & 580\,ms & 686 \tabularnewline
    Two checks of a reflex look & 760\,ms & 690\,ms & 170 \tabularnewline
    Reflex look (checks 0.1\,s apart) & $\approx$0.86\,s & --- & est. \tabularnewline
    Reflex refresh (two looks staggered) & $\approx$0.43\,s & --- & est. \tabularnewline
    \lgrp{latsign}{Reaction to a sign}
    Signal to interrupt action & $<$3\,ms & 0\,ms & 9 \tabularnewline
    Signal to motion command at robot & 146\,ms & 124\,ms & 8 \tabularnewline
    Sign to motion command (latency) & $\approx$1.2\,s & --- & est. \tabularnewline
    \lgrp{latevt}{Infrequent, on events only}
    Chat brain LLM call & 7.4\,s & 6.7\,s & 15 \tabularnewline
    Planner LLM call & 8.3\,s & 7.8\,s & 22 \tabularnewline
    Builder: compile one step & 11.0\,s & 11.8\,s & 3 \tabularnewline
    \bottomrule
  \end{tabular}
\end{table}

\subsubsection{Task execution (Q2)}
The robot demonstrated strong capability in the all five tasks families (Fig.~\ref{fig:trials}). For the hand signals, the planner wrote a plan that faces the person, follows them until a stop sign and turns on a turn sign; after a stop, it restarted the plan to wait for the next sign. In conditional search, the chat brain looked around, picked out the right cone beside the minion and warned the planner about a closer stand-alone cone; the planner turned 8$^\circ$ and walked to the cone with a compiled guard that stops in front of it. Beyond the line of sight, the first plan walked past the bin but did not find the minion. The planner looked around, wrote a new plan that walked further around the bin, and this time the robot found the minion and walked up to it. For the thermal search, the planner looked around, identified but ignored a charging battery which was hotter than the environment, found a 56.5\,$^\circ$C spot in the thermal picture, zoomed in with the color camera to identify a bottle of hot water and walked up to it, stopping 0.76\,m away.

\subsubsection{Acquiring behaviors (Q3)}
Given a prompt and a single demonstration, the robot acquired a new sign. The person asked it to do a 360$^\circ$ turn when they made a sign and showed the sign once. The chat brain took a picture, added the sign to the reflex as ``both arms raised high above the head with fingertips touching'', and the reflex caught the very next showing of the sign, after which the robot nodded and turned. ``start follow'',``stop'' and ``turn'' are all acquired this way.


\section{Failure Modes}
\emph{Long horizons.} We asked the robot, in five sessions, to visit a minion, a bottle of hot water and a pair of shoes in strict order, one of them hidden behind the bin. Instead of splitting the task into one short plan per object, the planner wrote the whole task as one graph of 25--36 steps, with retries and recovery branches for every object. Each such graph took 23--37\,s to generate, against 8.5\,s for the 9-step graph of the thermal search. When a step failed, the planner rewrote the whole graph rather than its first part, and the robot reached the first object in only two sessions and never the second. The planner should instead decompose a long task into stages and plan each one as it comes, with what the previous stage found. We have since changed the planner to do so: it names a long task's stages in words, plans one stage of at most 15 states at a time, and when a stage is over it plans the next one or retries the failed one only. We have not yet evaluated this change on the robot.

\emph{Network and perception.} When the connection to the fast decision model dropped, the reflex failed and was rebuilt about 9\,s later, and signs in between went unseen; a model on the head's computer would remove this dependence. The follower lost the person twice, and once a step searching for them held the head the follower needed. Recognition from a description and one demonstration also misses subtle signs and signs that span several frames.

\section{Conclusion}
\label{sec:conclusion}

We present \sys{}, a transferable framework for responsive, self-organizing agentic robots. A planner LLM writes tasks as semi-formal task graphs that it reorganizes on events, reflexes, interrupts and a safety layer make the time-critical decisions in code, and the framework reaches the robot only through tools, so it is not tied to particular hardware. With Razmo, a portable head that decouples gaze from locomotion, on a walking humanoid, \sys{} turned hand signals into actions, searched under conditions and out of sight, and acquired a new reflex from a prompt and one demonstration. Next, we will extend it with more comprehensive and quantitative evaluations, including on other hardware.



\bibliographystyle{plainnat}
\bibliography{references}

\end{document}